%% file: main.tex
\documentclass[11pt]{article}
\usepackage[margin=1in]{geometry}
\usepackage{amsmath,amssymb,amsthm,mathtools,booktabs}
\usepackage{float}
\usepackage[unicode]{hyperref}
\input{macros}

\title{Measuring the Influence of Additional Data:\\
Asymptotics of Posterior Loss Covariance and Variance in Singular Models}
\author{Fumito Nakamura, Shohei Matsugu\\ GMO Internet Group, Inc., Tokyo, Japan}
\date{}

\begin{document}
\maketitle
\input{abstract}
\input{sec1}
\input{sec2}
\input{sec3}
\input{sec4}
\input{sec5}
\input{sec6}
\bibliographystyle{plain}
\bibliography{refs}
\input{appendix}
\end{document}

%% file: macros.tex
\theoremstyle{plain}
\newtheorem{proposition}{Proposition}[section]
\newtheorem{lemma}[proposition]{Lemma}
\newtheorem{corollary}[proposition]{Corollary}
\newtheorem{claim}[proposition]{Claim}
\newtheorem{openproblem}{Open Problem}

%% file: abstract.tex
\begin{abstract}

Continual fine-tuning of large models on data from a different environment can cause catastrophic
forgetting of previously learned tasks.
Quantifying the influence of additional data before training could inform decisions about how much
past data to mix in and how strongly to weight the additional data.
As a first-order, local measure of this influence, we study the covariance between the losses on the
original and additional data, and the variance of the loss on the additional data, under the
Bayesian posterior distribution given the original data.
For regular models, their asymptotic behavior can be computed with a Gaussian approximation to the
posterior, but it is not yet well understood for singular models, including hierarchical models.
We consider the case where the expected loss on the additional data is dominated by a constant
multiple of that on the original data.
Under absolute continuity and analyticity conditions, we prove that the two expected losses can be
written in a common form after resolution of singularities, and we prove identities for this
covariance and variance that hold exactly under the renormalized posterior, a limiting form of the
posterior.
Under additional convergence assumptions, we derive asymptotic formulas for the covariance and
variance averaged over the data and identify their leading coefficients.
We do not verify these assumptions for any singular model in this version.
In these formulas, the part of the averaged variance that is quadratic in the sample-size ratio is
not determined by the average ratio of the two expected losses alone.
We also give a design for numerical comparisons in small-scale reduced-rank regression.
\end{abstract}

%% file: sec1.tex
\setcounter{section}{0}
\section{Introduction}

Training a model on additional data can substantially degrade its performance on previously learned
tasks.
This phenomenon is called catastrophic forgetting \cite{kirkpatrick2017,wang2024survey}.
Proposed remedies include regularization that limits parameter changes and replay that mixes past
data into training \cite{kirkpatrick2017,rolnick2019}.
Repeated training and evaluation, however, make it costly to decide which data to add and in what
quantity.
In robot learning, for example, training on data pooled from many different robots has been reported
to improve the capabilities of individual robots \cite{openx2023rtx}.
Learning new tasks, on the other hand, has been reported to sharply lower success rates on earlier
tasks \cite{du2026memoryanchors}.
We therefore want to assess, before training, how additional data will affect previously learned
tasks.

Influence functions are a standard tool for measuring how data affect a model \cite{koh2017}.
In Bayesian inference, analogous quantities arise as covariances under the posterior distribution
\cite{giordano2018,iba2026wkernel}.
Kreer et al.~\cite{kreer2025bif} measured the influence of an observation using the fact that the
derivative of a posterior expectation with respect to its weight equals the negative of the
posterior covariance with its loss.
Adam et al.~\cite{adam2025losskernel} studied the posterior covariance between the losses of two
observations under the name \emph{loss kernel}.
The response of a posterior expectation to a perturbation of the data distribution can likewise be
written as a posterior covariance with the change in loss
\cite{baker2025structural,elliott2026primer}.

In regular models, a Gaussian distribution approximates the posterior at large sample sizes.
The leading term of a posterior covariance can then be expressed using the inverse loss Hessian and
corresponds to the classical influence function \cite{elliott2026primer}.
This expression presupposes a nondegenerate Fisher information matrix.
In models with hierarchical structure or latent variables, however, the map from parameters to
probability distributions need not be one-to-one, and the Fisher information matrix can be
degenerate.
Such models are called singular \cite{watanabe2009}.
Neural networks and reduced-rank regression are singular models
\cite{aoyagi2005,watanabe2009,wei2023singular}.
The convolutional networks and transformers used in deep learning are multilayer neural networks,
and so are the diffusion policies and vision-language-action models used as robot policies
\cite{du2026memoryanchors}.

To the best of our knowledge, for the ordinary Bayesian posterior of a singular model, no existing
result gives the leading coefficient, after averaging over the data, of the covariance with the loss
on an independent sample from a different distribution, or of the part of the variance of that loss
that is quadratic in the ratio of the two sample sizes.
The part linear in this ratio is related to per-observation posterior variances studied in
\cite{iba2023pcic,looten2026}, and we do not count it among our contributions (Section 1.1).
The aim of this paper is to derive these coefficients.
To do so, we use the method of singular learning theory, in which resolution of singularities puts
the loss in standard form \cite{watanabe2009}.

Our setting is as follows.
Let \(q\) and \(q^*\) denote the distributions of the original and additional data.
We draw independent samples \(D_n,D_m^*\) of sizes \(n,m\), respectively.
We call quantities associated with the original data ``old'' and those associated with the
additional data ``new.'' For input \(x\) and output \(y\), we assume that the learning model
\(p(y\mid x,w)\) realizes the old conditional distribution.
We fix one parameter satisfying \(q(y\mid x)=p(y\mid x,w_0)\) and denote it by \(w_0\) (Section
2.1).
In a singular model, this parameter need not be unique.
Write \(L_n(w),L_m^*(w)\) for the old and new average negative log likelihoods.
Under the posterior \(p(w\mid D_n)\) given only the old data, we consider the quantities

\[
 \begin{gathered}
 K_n(w)=L_n(w)-L_n(w_0),\quad
 K_m^*(w)=L_m^*(w)-L_m^*(w_0),\\
 W=\operatorname{Var}_w[nK_n(w)],\quad
 C=\operatorname{Cov}_w(nK_n(w),mK_m^*(w)),\quad
 V=\operatorname{Var}_w[mK_m^*(w)].
 \end{gathered}
\]

Here \(nK_n(w)\) and \(mK_m^*(w)\) are the sums of the old and new losses relative to \(w_0\).
Drawing the parameter from the posterior gives the variances and covariance \(W,C,V\), where
\(\operatorname{Var}_w\) and \(\operatorname{Cov}_w\) denote posterior variance and covariance.

The covariance \(C\) measures whether parameters that fit the old data better also fit the new data
better.
By definition, \(C\) is the sum, over all pairs consisting of one old and one new observation, of
the pairwise posterior loss covariances studied by Adam et al.~\cite{adam2025losskernel}.
When \(C\) is positive, parameters with relatively low old loss tend also to have low new loss.
Moreover, \(-C\) is the derivative, at weight zero, of the posterior mean of the old loss with
respect to a weight \(\varepsilon\) placed on the new loss in the posterior (Section 2.1).
A positive \(C\) thus means that tilting the posterior toward lower new loss lowers the old loss to
first order.

To describe the strength of this association by a single number, we divide the covariance averaged
over both samples by the geometric mean of the two averaged variances, giving
\(A_n=E_{D_n,D_m^*}[C]\big/\sqrt{E_{D_n,D_m^*}[W]\,E_{D_n,D_m^*}[V]}\).
The quantity \(A_n\) is a correlation coefficient and takes values between \(-1\) and \(1\)
(Proposition~\ref{prop:2.1}).
A larger \(A_n\) means a stronger positive linear association, under the joint law of the samples
and the posterior draw, between the old loss and the new loss, each centered at its posterior mean.
In the regular case, the leading term of \(A_n\) under the Gaussian approximation is in absolute
value at most \(1/\sqrt3\), even when \(q^*=q\) (Section 2.3).
If \(A_n\) is close to \(0\), the two losses are nearly uncorrelated.
If it is negative, parameters with lower old loss tend to have higher new loss.
We regard \(A_n\) as a candidate guide for choosing additional data, and we study how its asymptotic
value is determined by the difference between the two distributions.
However, \(A_n\) is a quantity under the posterior before further training, and we do not address
its relation to performance after further training.

Three averages determine \(A_n\), of which \(E_{D_n,D_m^*}[W]\) is independent of the new
distribution.
We therefore ask how a change from \(q\) to \(q^*\) enters \(E_{D_n,D_m^*}[C]\) and
\(E_{D_n,D_m^*}[V]\).
Throughout the asymptotic analysis, we fix the parameter dimension \(d\) and take
\(\rho_n=m/n\to\rho\in(0,\infty)\).

We study these coefficients using singular learning theory.
The expected loss \(K\) under the old distribution becomes a monomial in the coordinates supplied by
a resolution map \(g\): in coordinates \(u\) we have \(K\circ g=u^{2k}\).
We focus on the case in which the absolute value of the expected loss \(K^*(w)\) under the new
distribution is bounded near the zeros of \(K(w)\) by a constant multiple of \(K\) (condition (C3),
Section 3.1).
In this case, under (C1) and (C2), the resolution chosen for the old distribution also makes
\(K^*\circ g\) divisible by the same monomial \(u^{2k}\), so the same coordinates serve for both
losses.
The analysis has two steps.
First, we prove identities for covariance and variance within the posterior that retains only the
leading contributions in the large-sample limit (the renormalized posterior, Section 4.1).
Second, under Assumptions A0--A5 on passage from finite samples to the limit, we derive asymptotic
formulas for \(E_{D_n,D_m^*}[C]\) and \(E_{D_n,D_m^*}[V]\).
At finite sample sizes, the average of \(V\) over the new sample splits exactly into the posterior
variance of \(K^*(w)\) multiplied by \(m^2\) and a term proportional to \(m\) that arises from the
fluctuation of the loss on a single new observation (Proposition~\ref{prop:2.2}).
This is why the asymptotic formula for \(E_{D_n,D_m^*}[V]\) has a term proportional to \(\rho^2\)
and a term proportional to \(\rho\).

Our contributions are the following three points.
The first two are proved.
The third is derived under Assumptions A0--A5.

\begin{itemize}
\item \textbf{Common representation (Proposition~\ref{prop:3.2}, Section 3.1).} Under absolute
continuity (C1), analyticity under the new distribution (C2), and domination of the expected loss
(C3), we prove that \(K^*\circ g=u^{2k}(1+R)\) in the original resolution coordinates for the old
distribution.
The function \(R\) is bounded and analytic.
Wherever \(K(w)\ne0\), it equals the ratio \(K^*(w)/K(w)\) of the two expected losses minus one.
On a region covered by finitely many coordinate neighborhoods, this representation with bounded
\(R\) is equivalent to (C3).
\item
\textbf{Identities within the renormalized posterior (Proposition~\ref{prop:4.1}, Section 4.2).} We
prove covariance and variance identities for the two quantities corresponding to the old and new
losses.
The proof uses a known integration-by-parts formula for the renormalized posterior.
Besides the mean of \(R\), the identities involve the covariance of the variable corresponding to
the old expected loss with \(R\) and fluctuation coefficients weighted by \(R\).
\item
\textbf{Coefficients of the averaged covariance and variance (Eqs.~\eqref{eq:4.11} and \eqref{eq:4.12}, Section 4.3).}
Under Assumptions A0--A5, the identities in Proposition~\ref{prop:4.1} identify the leading
coefficient of \(E_{D_n,D_m^*}[C]\) and the coefficient of the part of the leading term of
\(E_{D_n,D_m^*}[V]\) proportional to \(\rho^2\) (Claim~\ref{claim:4.2}).
\end{itemize}

When \(R\) takes the same constant value on all leading contributions, the formulas simplify under
the assumptions of Claim~\ref{claim:4.2} (Corollary~\ref{cor:4.3}).
We can then describe the limit and sign of \(A_n\) whenever the denominator has a positive limit
(Section 4.4).
For regular models, the leading terms of the formulas in Claim~\ref{claim:4.2} agree with those
computed from the Gaussian approximation in Section 2.3 (Section 4.5).
The coefficients are then expressed in terms of the expected loss Hessians under the two
distributions and the score covariance matrix under the new distribution.

The scope of these results is as follows.
We assume that the learning model realizes the old distribution and that condition (C3) holds.
We give no asymptotic formula when (C3) fails (Section 6.1).
Of Assumptions A0--A5, A3--A5 concern passage from finite samples to the limit, and we do not derive
them from the learning model here (Open Problems~\ref{op:3} and~\ref{op:4}).
Nor do we examine whether the analyticity conditions of this paper hold for neural networks (Section
6.2).

For numerical comparison, Section 5 gives a design based on rank-1 reduced-rank regression.
We report no numerical results in this version.
In this design the old inputs and the prior are isotropic.
In that case, whenever its expectation is finite, the averaged covariance coincides with its value
when \(R\) is replaced by a constant.
The effect of a nonconstant \(R\) is therefore to be examined through the coefficient of \(\rho^2\)
in the averaged variance (Section 5.2).
Section 6.4 summarizes the limitations and open problems.

The rest of the paper is organized as follows.
Section 2 defines the distributions, losses, and posterior, establishes two finite-sample
identities, and describes the regular case, the conditions from singular learning theory, and the
standard form under the old distribution.
Section 3 introduces the common representation and the classification by local order, and gives
examples.
Section 4 defines the renormalized posterior and presents the identities within it, the conditional
asymptotic formulas, the corollary for constant \(R\), the limit of \(A_n\), and the correspondence
with the regular case.
Section 5 gives a design for numerical comparisons in small-scale reduced-rank regression and
identifies the comparisons still outstanding.
Section 6 discusses other local orders, extensions to local posteriors, and limitations.
Section 7 concludes.

\subsection{Related work}

\textbf{Continual learning and data selection.} Loss of earlier performance after training on new
data has been reported for image classification \cite{delange2021survey,wang2024survey}, large
language models \cite{luo2023forgetting}, and robot policies \cite{du2026memoryanchors,zhu2026vla}.
For pre-trained vision models, fine-tuning has been reported to give lower accuracy under
distribution shift than the zero-shot model \cite{wortsman2022wiseft} or than linear probing
\cite{kumar2022lpft}.
Remedies include regularization that limits changes in parameters or outputs
\cite{kirkpatrick2017,li2016lwf}, replay
\cite{demassondautume2019episodic,rebuffi2017icarl,rolnick2019,sun2020lamol,zhu2026vla}, and prompts
or adapters attached to a pre-trained model \cite{biderman2024lora,liu2024tail,wang2022l2p}, and a
benchmark is available for robot manipulation \cite{liu2023libero}.
In robot learning, pooling data from many robots has been reported to give positive transfer
\cite{openx2023rtx}, whereas naive pooling of heterogeneous data has been reported to cause negative
transfer \cite{wang2026vlascaling}.
For the choice of data, transferability scores and task embeddings estimate, without carrying out
the transfer for each candidate, which pre-trained model or source task suits a new task
\cite{achille2019task2vec,nguyen2020leep,vu2020transferability,you2021logme}.
Data attribution and valuation methods relate a model's predictions or performance to individual
training examples \cite{ghorbani2019,grosse2023influence,koh2017,park2023trak}, and have been used
to select fine-tuning data and to curate demonstrations \cite{agia2025cupid,xia2024less}.
The weights of a data mixture have also been optimized directly \cite{hejna2025remix}.
The relation between forgetting and task similarity has been examined empirically
\cite{ramasesh2021anatomy} and analytically in a teacher--student model and in linear regression
\cite{evron2022,lee2021teacherstudent}.
These studies mainly concern performance on the new task or the attribution of individual
predictions.
We study a different object: how the losses on the original and additional data vary together under
the Bayesian posterior given the original data, and the asymptotic form of this association in
singular models.

\textbf{Measuring data influence by posterior covariance.} Kreer et al.~\cite{kreer2025bif}, Adam et
al.~\cite{adam2025losskernel}, and Baker et al.~\cite{baker2025structural} define posterior
covariances between losses or between an observable and a loss, and estimate them numerically under
a posterior localized near an optimal parameter.
They do not give asymptotic forms in singular models.
Elliott and Murfet~\cite{elliott2026primer} give the leading covariance term in the regular case.
For singular models they suggest using covariance asymptotics to study the singular geometry of the
loss, without giving a formula.
The closest work to ours is that of Elliott and Murfet~\cite{elliott2026estimators}.
In singular models they study the response of posterior expectations to perturbations of the data
distribution (linear response), namely the posterior covariance with the change in loss.
They show that an estimator based on the empirical posterior is consistent and asymptotically
unbiased.
Their regime takes the inverse temperature \(\beta\) such that \(n\beta\to\infty\) and
\(\beta\to0\).
They construct the estimator from the same sample that determines the posterior and do not give the
limiting covariance coefficient.
We identify coefficients for the ordinary Bayesian posterior at inverse temperature \(\beta=1\) and
for a new sample independent of the sample determining the posterior.

\textbf{Bayesian prediction under distribution shift.} Shimodaira~\cite{shimodaira2000} gave a
density-ratio-weighted likelihood and an information criterion for regular models under covariate
shift.
Yamazaki et al.~\cite[Sec.~3.2 and Theorem~2]{yamazaki2007} studied Bayesian generalization error
when the training and evaluation distributions differ, including in nonregular models, and gave an
upper bound for bounded density ratios.
Iba and Yano~\cite{iba2023pcic} derived a posterior covariance information criterion for weighted
inference, including covariate shift, and established its asymptotic unbiasedness even in singular
models.
The coefficient of the term proportional to \(\rho\) in our formula for the averaged variance
(\(2\nu^*\) in the notation of Section 4.1) is related to the density-ratio-weighted per-observation
posterior variance in the correction term of this criterion \cite[Sec.~3.1]{iba2023pcic}.
In a preprint on the Bayes--Gibbs gap for one new observation, Looten~\cite{looten2026} expresses
this quantity as the contraction of a tensor independent of \(q^*\) with a matrix determined by
\(q^*\), assuming realizability under the old distribution, Watanabe's fundamental conditions, and a
compactly supported prior.
We therefore do not count this coefficient among our contributions; what we identify is the
coefficient of the part of the averaged variance proportional to \(\rho^2\) and the coefficient of
the averaged covariance.

\textbf{Singular learning theory.} The standard form of the loss and the asymptotic analysis of
posterior integrals are due to Watanabe~\cite{watanabe2009}.
For data from the same distribution, the real log canonical threshold (learning coefficient)
\(\lambda\) and the singular fluctuation \(\nu\) describe the posterior behavior of the loss
\cite{watanabe2009,watanabe2010jmlr}.
Watanabe~\cite{watanabe2010jmlr} relates the sum of the per-observation posterior variances
(functional variance) to the singular fluctuation.
Wei et al.~\cite{wei2023singular} discuss what the singular nature of neural networks implies for
deep learning.
An argument close to the proof of Proposition~\ref{prop:3.2} is known for a single distribution: on
a resolution of another function, the expected loss can be written as a monomial times a bounded
coefficient \cite[Sec.~7.8]{watanabe2009}.
We explain the difference in Section 3.1.
The real log canonical threshold for reduced-rank regression is due to Aoyagi and
Watanabe~\cite{aoyagi2005}.

%% file: sec2.tex
\setcounter{section}{1}
\section{Setting and basic assumptions}

In this section we set up the problem and define the objects of the analysis.
Section 2.1 defines the distributions of the old and new data, the losses, and the posterior, and
introduces the posterior variances and covariance \(W\), \(C\), \(V\) of the losses and the
correlation \(A_n\) between the old and new losses.
Section 2.2 establishes two identities that hold at finite sample sizes.
Section 2.3 first computes the leading terms of the averages of \(W\), \(C\), \(V\) in the regular
case and then states the conditions for treating the singular case and the standard form of the loss
under the old distribution.

Table 1 lists the main symbols. The last column gives the section in which each is defined.

\begin{table}[H]
\small
\noindent\textbf{Table 1: Notation}\par

\noindent
\begin{tabular}{@{}p{0.25\linewidth}p{\dimexpr0.62\linewidth-4\tabcolsep\relax}p{0.13\linewidth}@{}}
\toprule
Symbol & Meaning & Defined in \\
\midrule
\(z=(x,y)\) & Observation with input \(x\) and output \(y\) & 2.1 \\
\(q,\ q^*\) & Old and new joint distributions of input and output & 2.1 \\
\(D_n,\ D_m^*\) & Old sample of size \(n\) and new sample of size \(m\) & 2.1 \\
\(\rho\) & Limit of the sample-size ratio \(m/n\) & 2.1 \\
\(w,\ w_0\) & Parameter and reference parameter (one fixed parameter realizing the old distribution) & 2.1 \\
\(p(y\mid x,w),\ \varphi(w)\) & Learning model and prior distribution & 2.1 \\
\(f(z,w)\) & Log density ratio relative to \(w_0\) & 2.1 \\
\(K,\ K^*,\ \delta^*\) & Expected losses under the old and new distributions (expectations of \(f\)) and their difference \(K^*-K\) & 2.1 \\
\(L_n,\ L_m^*\) & Average negative log likelihoods on the old and new samples & 2.1 \\
\(K_n,\ K_m^*\) & Sample means of \(f\) on the old and new samples & 2.1 \\
\(p_\beta(w\mid D_n)\) & Posterior given only the old sample at inverse temperature \(\beta\) (at \(\beta=1\), denoted by \(p(w\mid D_n)\)) & 2.1 \\
\(E_w,\ \operatorname{Var}_w,\ \operatorname{Cov}_w\) & Expectation, variance, and covariance under \(p(w\mid D_n)\) & 2.1 \\
\(E_{D_n},\ E_{D_m^*},\ E_{D_n,D_m^*}\) & Expectations over the old sample, the new sample, and both samples & 2.1 \\
\(W,\ C,\ V\) & Variance of \(nK_n(w)\), covariance between \(nK_n(w)\) and \(mK_m^*(w)\), and variance of \(mK_m^*(w)\) & 2.1 \\
\(A_n\) & \(E_{D_n,D_m^*}[C]\big/\sqrt{E_{D_n,D_m^*}[W]\,E_{D_n,D_m^*}[V]}\) & 2.1 \\
\(I,\ I^*,\ J^*\) & In the regular case: Hessians of the expected loss under the old and new distributions, and covariance matrix of the score under the new distribution & 2.3 \\
\(g,\ u,\ k\) & Resolution map, local coordinates, and multi-index (\(K\circ g=u^{2k}\)) & 2.3 \\
\(a(z,u),\ \mu^*(u)\) & Coefficient obtained by dividing \(f\) by \(u^k\) and its expectation under the new distribution & 2.3, 3.1 \\
\(R(u),\ R_j\) & Coefficient in \(K^*\circ g=u^{2k}(1+R)\) and its value on leading contribution \(j\) (Section 4 abbreviates \(R_j\) as \(R\)) & 3.1, 3.2 \\
\(\lambda,\ m_{\mathrm{mult}}\) & Learning coefficient under the old distribution and its multiplicity & 3.2 \\
\(t\) & Renormalized variable corresponding to the finite-sample quantity \(nK(w)\) & 4.1 \\
\(\xi_j,\ \xi_j^*\) & Limiting empirical process of the old sample and the new-sample process & 4.1 \\
\(\langle\,\cdot\,\rangle_\beta\) & Expectation under the renormalized posterior \(\Pi_{\xi,\beta}\) (subscript omitted at \(\beta=1\)) & 4.1 \\
\(\psi\) & \(1+R_j\) & 4.1 \\
\(\nu^H,\ \kappa^H\) & Fluctuation coefficients weighted by the function \(H\) (\(\nu=\nu^1(1)\), \(\kappa=\kappa^1\)) & 4.1 \\
\(G^*,\ \nu^*\) & Covariance kernel under the new distribution and coefficient of the new-sample fluctuation (entering \eqref{eq:4.12} as \(2\rho\nu^*\)) & 4.1 \\
\(X_{\mathrm{ren}},\ Y_{\mathrm{ren}}\) & Quantities corresponding to \(nK_n(w)\) and \(mK_m^*(w)\) in the renormalized posterior & 4.1 \\
\(r_1,\ b_R\) & Expectation of \(R\) and covariance between \(t\) and \(R\), averaged over the limiting empirical process of the old sample & 4.3 \\
\bottomrule
\end{tabular}
\end{table}

\subsection{Distributions, losses, and posterior}

Write \(x\) for the input, \(y\) for the output, and \(z=(x,y)\) for the observation.
The old distribution \(q\) and the new distribution \(q^*\) are joint distributions of input and
output.
We write
\[
 q(x,y)=q(x)\,q(y\mid x),\qquad
 q^*(x,y)=q^*(x)\,q^*(y\mid x).
\]
Both the input distribution and the conditional distribution may change.
Hereafter a superscript ``\(*\)'' denotes quantities associated with the new distribution.
We take the old sample \(D_n\) to consist of \(n\) i.i.d.\ observations from \(q\) and the new
sample \(D_m^*\) to consist of \(m\) i.i.d.\ observations from \(q^*\), and write
\[
 D_n:=(Z_1,\ldots,Z_n)\sim q^n,\qquad
 D_m^*:=(Z_1^*,\ldots,Z_m^*)\sim (q^*)^m.
\]
Here \(Z_i=(X_i,Y_i)\) and \(Z_r^*=(X_r^*,Y_r^*)\).
The two samples are independent of each other.
In the asymptotic analysis we fix the parameter dimension and let the two sample sizes grow
proportionally, so that the terms of order \(m^2\) and \(m\) in \eqref{eq:2.2} are both retained in
the limit, and take
\[
 \rho_n:=\frac mn\longrightarrow\rho\in(0,\infty).
\]

Let \(w\in\mathcal W\subset\mathbb R^d\) denote the parameter.
We consider a learning model \(p(y\mid x,w)\) for the conditional distribution of the output \(y\)
given the input \(x\), and a prior distribution \(\varphi(w)\).
The learning model does not include the input distribution.

We assume that the learning model realizes the old distribution: \(q(y\mid x)=p(y\mid x,w_0)\) for
some parameter \(w_0\in\mathcal W\).
We fix one such \(w_0\) as the reference parameter.
We define the log density ratio relative to \(w_0\) by
\[
 f(z,w):=\log\frac{p(y\mid x,w_0)}{p(y\mid x,w)},\qquad z=(x,y).
\]

We define the expected losses and their difference by
\[
 K(w):=E_{Z\sim q}[f(Z,w)],\qquad
 K^*(w):=E_{Z\sim q^*}[f(Z,w)],\qquad
 \delta^*(w):=K^*(w)-K(w).
\]
We call \(K\) the \emph{average log likelihood ratio function} \cite{watanabe2018}.
Realizability under the old distribution makes \(K\) nonnegative.
In contrast, \(K^*\) averages the loss difference relative to the reference parameter under the new
distribution and need not be nonnegative.

We define the average negative log likelihoods by
\[
 L_n(w):=-\frac1n\sum_{i=1}^n\log p(Y_i\mid X_i,w),\qquad
 L_m^*(w):=-\frac1m\sum_{r=1}^m\log p(Y_r^*\mid X_r^*,w).
\]
Replacing the expectations in \(K\) and \(K^*\) by sample means gives
\[
 K_n(w):=\frac1n\sum_{i=1}^n f(Z_i,w)=L_n(w)-L_n(w_0),\qquad
 K_m^*(w):=\frac1m\sum_{r=1}^m f(Z_r^*,w)=L_m^*(w)-L_m^*(w_0).
\]
Thus \(nK_n(w)\) and \(mK_m^*(w)\) are the sums of the losses on the old and new samples relative to
\(w_0\).

For inverse temperature \(\beta>0\), we define the posterior given only the old sample by
\[
 p_\beta(w\mid D_n)
 :=\frac{1}{Z_{D_n}(\beta)}\exp\{-\beta nL_n(w)\}\varphi(w),\qquad
 Z_{D_n}(\beta)
 :=\int_{\mathcal W}\exp\{-\beta nL_n(w)\}\varphi(w)\,dw.
\]
We assume \(0<Z_{D_n}(\beta)<\infty\) and denote expectation under this distribution by
\(E_{w\mid D_n,\beta}[\,\cdot\,]\).
At \(\beta=1\) we write \(p(w\mid D_n):=p_1(w\mid D_n)\) and denote expectation, variance, and
covariance by \(E_w[\,\cdot\,]\), \(\operatorname{Var}_w[\,\cdot\,]\), and
\(\operatorname{Cov}_w(\cdot,\cdot)\), respectively.

We define the posterior variances and covariance by
\[
 W:=\operatorname{Var}_w[nK_n(w)],\qquad
 C:=\operatorname{Cov}_w(nK_n(w),mK_m^*(w)),\qquad
 V:=\operatorname{Var}_w[mK_m^*(w)].
\]
Since \(L_n(w_0)\) and \(L_m^*(w_0)\) are constant in \(w\), we have
\[
 W=\operatorname{Var}_w[nL_n(w)],\qquad
 C=\operatorname{Cov}_w(nL_n(w),mL_m^*(w)),\qquad
 V=\operatorname{Var}_w[mL_m^*(w)].
\]
Thus \(W\) is the variance of the old-sample loss, \(C\) the covariance of the old- and new-sample
losses, and \(V\) the variance of the new-sample loss.
For the same reason, we can also write the posterior as
\(p_\beta(w\mid D_n)\propto\exp\{-\beta nK_n(w)\}\varphi(w)\).
The quantities \(W\), \(C\), and \(V\) vary across samples, but we write them without subscripts for
the samples or the sample sizes.

Up to sign, the covariance \(C\) and the variance \(V\) are the first-order responses of the
posterior means of the old- and new-sample losses to placing weight on the new sample.
For \(\varepsilon\ge0\), let \(E_\varepsilon\) denote expectation under
\(p_\varepsilon(w)\propto\exp\{-nK_n(w)-\varepsilon mK_m^*(w)\}\varphi(w)\).
Whenever differentiation under the integral sign is permitted (for instance, when \(K_n\) and
\(K_m^*\) are bounded on the support of \(\varphi\)), the following identity, used in
\cite{kreer2025bif}, holds:
\[
 \frac{d}{d\varepsilon}E_\varepsilon[nK_n]\Big|_{\varepsilon=0}=-C,\qquad
 \frac{d}{d\varepsilon}E_\varepsilon[mK_m^*]\Big|_{\varepsilon=0}=-V.
\]
Here the derivative at \(\varepsilon=0\) is the right derivative.
The posterior given both samples corresponds to \(\varepsilon=1\), which this first-order term need
not approximate.

To measure the association between the old and new losses by a single number, we normalize the
covariance averaged over both samples by the two averaged variances, giving
\[
 A_n:=\frac{E_{D_n,D_m^*}[C]}{\sqrt{E_{D_n,D_m^*}[W]\,E_{D_n,D_m^*}[V]}}.
\]
Here \(E_{D_n,D_m^*}[\,\cdot\,]\) denotes expectation over both samples, and we assume a positive
denominator.
Under the joint distribution of the samples and the posterior draw, \(A_n\) equals the correlation
between the old and new losses after centering each by its posterior expectation
(Proposition~\ref{prop:2.1}).

The quantity \(A_n\) has the following meaning.
Among the parameters consistent with the old sample, select one whose old-sample loss is lower than
its posterior mean by a given amount.
The new-sample loss is then predicted, in the least-squares sense, to be lower than its posterior
mean by that amount times \(E_{D_n,D_m^*}[C]/E_{D_n,D_m^*}[W]\).
The fraction of the variability of the new-sample loss explained by this linear relation is
\(A_n^2\).
A value of \(A_n\) close to \(1\) indicates a strong positive linear association between the two
posterior-centered losses under the joint law of the samples and the posterior draw.
A negative value indicates a negative linear association.
Since \(A_n\) is determined by the three averages \(E_{D_n,D_m^*}[W]\), \(E_{D_n,D_m^*}[C]\), and
\(E_{D_n,D_m^*}[V]\), we focus on these averages below.

\subsection{Finite-sample identities}

We establish two identities for finite \(n\) and \(m\).
Neither uses an asymptotic approximation or the conditions of Section 2.3.

\begin{proposition}[Correlation of posterior-centered losses]
\label{prop:2.1}%
Consider the joint law obtained by generating both samples and then drawing \(w\sim p(w\mid D_n)\).
Set
\[
 \widetilde X:=nK_n(w)-E_w[nK_n(w)],\qquad
 \widetilde Y:=mK_m^*(w)-E_w[mK_m^*(w)].
\]
Suppose that both quantities are square integrable under this joint law and that
\(E_{D_n,D_m^*}[W]>0\) and \(E_{D_n,D_m^*}[V]>0\).
Then
\[
 A_n=\operatorname{Corr}(\widetilde X,\widetilde Y),\qquad
 |A_n|\le1.
\]
\end{proposition}

We give the proof in Appendix A. In general, \(A_n\) differs from the average
\(E_{D_n,D_m^*}[C/\sqrt{WV}]\) of the posterior correlations computed separately for each sample
pair.
The latter also requires positive \(W\) and \(V\) for each pair.

Of the three averages, those of \(C\) and \(V\) depend on the new sample as well.
We write \(E_{D_m^*}[\,\cdot\mid D_n]\) for expectation over the new sample with the old sample
fixed.
This differs from the expectation \(E_w[\,\cdot\,]\) over parameters.
Since the posterior is independent of that sample, taking expectation over it first expresses \(C\)
and \(V\) in terms of \(K^*\) and the contribution of a single new observation.

\begin{proposition}[Decomposition of the expectation over the new sample]
\label{prop:2.2}%
Fix the old sample \(D_n\). Assume that \(nK_n(w)\) and \(f(Z,w)\) are square integrable, that is,
\[
 E_w[(nK_n(w))^2]<\infty,\qquad
 E_{Z\sim q^*}\bigl[E_w[f(Z,w)^2]\bigr]<\infty.
\]
Then
\[
 E_{D_m^*}[C\mid D_n]
 =m\operatorname{Cov}_w(nK_n(w),K^*(w)),
 \tag{2.1}
 \label{eq:2.1}
\]
\[
 \begin{aligned}
 E_{D_m^*}[V\mid D_n]
 &=m^2\operatorname{Var}_w[K^*(w)]\\
 &\quad+m\left\{
 E_{Z\sim q^*}\bigl[\operatorname{Var}_w[f(Z,w)]\bigr]
 -\operatorname{Var}_w[K^*(w)]\right\}.
 \end{aligned}
 \tag{2.2}
 \label{eq:2.2}
\]
\end{proposition}

We give the proof in Appendix A. Setting \(e_z(w):=f(z,w)-K^*(w)\), we can write the quantity in
braces in \eqref{eq:2.2} as
\[
 E_{Z\sim q^*}\bigl[\operatorname{Var}_w[e_Z(w)]\bigr],
\]
which is nonnegative.
Thus the variance averaged over the new sample is the sum of the variance of \(mK^*(w)\) and a
fluctuation arising from a single new observation.
In Section 4 we study the behavior of the right-hand sides of \eqref{eq:2.1} and \eqref{eq:2.2} as
\(n\to\infty\).

\subsection{The regular case and the framework of singular learning theory}

The identities of Section 2.2 do not give the values of the three averages.
We study their leading terms as \(n\to\infty\).
First consider the regular case.
Suppose that the only zero of \(K\) is \(w_0\), that \(w_0\) is interior to \(\mathcal W\), that the
prior is positive at \(w_0\), and that the Fisher information matrix under the old distribution,
\[
 I:=\nabla^2K(w_0),
\]
is positive definite.
For large samples, we can then approximate the posterior \(p(w\mid D_n)\) by a Gaussian.
For the new distribution, set
\[
 I^*:=\nabla^2K^*(w_0),\qquad
 J^*:=\operatorname{Cov}_{Z\sim q^*}\bigl(\nabla f(Z,w_0)\bigr),
\]
and assume \(\nabla K^*(w_0)=0\).
Here \(\operatorname{Cov}_{Z\sim q^*}(\nabla f(Z,w_0))\) denotes the covariance matrix of the vector
\(\nabla f(Z,w_0)\).
Computing the leading terms of the three averages under the Gaussian approximation (Appendix B.1)
gives
\[
 \begin{gathered}
 E_{D_n,D_m^*}[W]\approx\frac d2,\qquad
 E_{D_n,D_m^*}[C]\approx\frac\rho2\operatorname{tr}(I^{-1}I^*),\\
 E_{D_n,D_m^*}[V]\approx\frac{3\rho^2}{2}\operatorname{tr}\bigl((I^{-1}I^*)^2\bigr)
 +\rho\operatorname{tr}(I^{-1}J^*),
 \end{gathered}
 \tag{2.3}
 \label{eq:2.3}
\]
and, when the denominator is positive,
\[
 A_n\approx
 \frac{\operatorname{tr}(I^{-1}I^*)}
 {\sqrt{d\,\bigl\{3\operatorname{tr}\bigl((I^{-1}I^*)^2\bigr)
 +\tfrac2\rho\operatorname{tr}(I^{-1}J^*)\bigr\}}}.
 \tag{2.4}
 \label{eq:2.4}
\]
Here \(\approx\) denotes the leading terms computed under the Gaussian approximation.
We do not bound the approximation error.
The assumption \(\nabla K^*(w_0)=0\) holds, for example, when only the input distribution changes
(\(q^*(y\mid x)=q(y\mid x)\)) and \(q^*(x)\) is absolutely continuous with respect to \(q(x)\); then
\(J^*=I^*\) under the usual regularity conditions for the conditional model.
If moreover \(q^*=q\), then \(I^*=J^*=I\), and the right-hand sides in \eqref{eq:2.3} become
\(d/2\), \(\rho d/2\), and \(3\rho^2d/2+\rho d\), respectively.
For \(q^*=q\), the right-hand side of \eqref{eq:2.4} equals \(1/\sqrt{3+2/\rho}\) (about \(0.447\)
at \(\rho=1\) and \(0.577\) as \(\rho\to\infty\)), and for any \(q^*\) its absolute value is at most
\(1/\sqrt3\) whenever the denominator is positive, because
\(\operatorname{tr}(I^{-1}I^*)^2\le d\operatorname{tr}\bigl((I^{-1}I^*)^2\bigr)\) (the eigenvalues
of \(I^{-1}I^*\) are real) and \(\operatorname{tr}(I^{-1}J^*)\ge0\).
These statements concern the regular Gaussian approximation \eqref{eq:2.4}; they are not bounds for
finite \(n\) or for singular models.

Related Gaussian-approximation expressions for posterior covariances of losses appear in
\cite{elliott2026primer,kreer2025bif}, and a trace of the same form as
\(\operatorname{tr}(I^{-1}I^*)\) appears in the expected loss of an estimator under covariate shift
\cite[Lemma~2]{shimodaira2000}.
In the regular case, Watanabe~\cite[Sec.~3(c)]{watanabe2023unknown} expands the hold-out
cross-validation loss using the score of the training sample, an independent score of the held-out
sample, and their inner product, the same ingredients as in Appendix B.1.
There the held-out sample comes from the same distribution as the training sample, and the object of
study is the variance over data sets of a predictive loss, not posterior variances and covariances
such as \(W\), \(C\), and \(V\).

The single-Gaussian calculation in \eqref{eq:2.3} assumes concentration near a unique, nondegenerate
minimizer.
It is not justified by this argument when the zero set is nonisolated or the Hessian at the relevant
minimizer is degenerate.
For example, in the reduced-rank regression of Section 3.3 we have
\(K=\tfrac12\lVert\boldsymbol a\rVert^2\lVert\boldsymbol b\rVert^2\).
Its zero set \(\{\boldsymbol a=0\}\cup\{\boldsymbol b=0\}\) does not consist of isolated points, and
the Hessian of \(K\) is degenerate at every point of this set.
To study the three averages in settings that include these singular cases, we use the framework of
singular learning theory based on resolution of singularities \cite{watanabe2009}.
In what follows, we require neither isolated zeros of \(K\) nor positive definiteness of \(I\).

We make the following assumptions.
The set \(\mathcal W\) is compact with nonempty interior and is defined by finitely many analytic
inequalities.
In a neighborhood of this set, \(w\mapsto f(\,\cdot,w)\) is analytic with values in \(L^s(q)\)
(\(s\ge6\)).
By an \(L^s(q)\)-valued analytic function we mean one that locally equals the sum of a power series
with coefficients in \(L^s(q)\) that converges absolutely in the \(L^s(q)\) norm.
The prior \(\varphi(w)\) is the product of a nonnegative analytic function and a positive smooth
function.
More precisely, we impose Watanabe's fundamental conditions (I), with exponent \(s\), and (II)
\cite[Definitions~6.1 and 6.3]{watanabe2009} on the density of the observation \(z=(x,y)\) given by
\(q(x)\,p(y\mid x,w)\).
Its log density ratio relative to \(w_0\) is the function \(f(z,w)\) in Section 2.1.

Under these conditions, \(K\) and \(f\) admit the following representation
\cite[Theorem~6.1]{watanabe2009}.
Denote the zero set of \(K\) by \(W_0:=\{w\in\mathcal W:K(w)=0\}\).
We assume in addition that \(K\) does not vanish identically on any open subset of \(\mathcal W\)
and that every neighborhood of \(W_0\) has positive prior mass.
There exist a constant \(\epsilon>0\), a real analytic manifold \(\mathcal M\), and a proper real
analytic map into an open set containing \(\{w\in\mathcal W:K(w)\le\epsilon\}\).
Denote the map by \(g\).
In every local coordinate (chart) of \(\mathcal M\), with coordinates \(u=(u_1,\ldots,u_d)\), we
have
\[
 K(g(u))=u^{2k},\qquad
 f(z,g(u))=u^k a(z,u),\qquad
 E_{Z\sim q}[a(Z,u)]=u^k.
 \tag{2.5}
 \label{eq:2.5}
\]
Here \(k=(k_1,\ldots,k_d)\) is a tuple of nonnegative integers depending on the chart.
We write \(u^k:=u_1^{k_1}\cdots u_d^{k_d}\) and \(u^{2k}:=u_1^{2k_1}\cdots u_d^{2k_d}\).
The function \(a(\,\cdot,u)\) is analytic in \(u\) with values in \(L^s(q)\).
We call \(g\) the resolution map, \eqref{eq:2.5} the standard form under the old distribution, and
the domain of the local coordinates a chart.

By \eqref{eq:2.5}, \(f\) has relatively finite variance: there exists \(c>0\) such that for all
\(w\in\mathcal W\) we have \(E_{Z\sim q}[f(Z,w)^2]\le cK(w)\) (see \cite[Definition~7]{watanabe2018}
for the definition).
Indeed, on each chart \(E_{Z\sim q}[f(Z,g(u))^2]=u^{2k}E_{Z\sim q}[a(Z,u)^2]\), and
\(E_{Z\sim q}[a(Z,u)^2]\) is bounded.
On the region \(K(w)>\epsilon\), \(E_{Z\sim q}[f(Z,w)^2]\) is bounded and \(K(w)\) exceeds
\(\epsilon\).
In our setting, where the old distribution is realizable, this property is a consequence of
\eqref{eq:2.5} and need not be assumed separately.

For the new distribution, we assume that \(f(z,w)\) is defined under \(q^*\) and that the integrals
used below are finite.
At this stage we require neither equality of supports nor \(q^*\ll q\).
Equation \eqref{eq:2.5} is a representation under the old distribution \(q\).
In Section 3 we represent the expected loss \(K^*\) under the new distribution on the same charts.
Section 3.1 gives conditions (C1)--(C3) for doing so.

%% file: sec3.tex
\setcounter{section}{2}
\section{Common representation and classification by local order}

In this section we represent the expected loss \(K^*\) under the new distribution on the coordinates
of the resolution of singularities chosen for the old distribution.
The conclusion is as follows.
Under conditions (C1)--(C3), on each chart of Section 2.3 we can write (Proposition~\ref{prop:3.2})

\[
 K^*\circ g(u)=u^{2k}\{1+R(u)\}.
\]

Here \(R\) is a bounded analytic function, and at points where \(K\ne0\) it equals the ratio of the
new and old expected losses minus \(1\), that is, \(K^*/K-1\).
Together with the standard form \(K\circ g=u^{2k}\) under the old distribution, this shows that the
two expected losses share the monomial \(u^{2k}\) as a factor.
We call this the \emph{common representation}.
The asymptotic formulas of Section 4 involve the coefficient \(R_j\) obtained by restricting \(R\)
to a leading contribution.

Section 3.1 establishes the common representation.
Section 3.2 defines the leading contributions and \(R_j\), and classifies distribution changes into
three types, including the case in which condition (C3) fails.
Section 3.3 gives examples.
Appendix D collects the terminology for resolution of singularities.

\subsection{Common representation}

Fix a chart on which the standard form \eqref{eq:2.5} of Section 2.3 holds.
We first state what follows when the factorization of the log density ratio also holds under the new
distribution.

\begin{proposition}[Consequences of the factorization]
\label{prop:3.1}%
Suppose that the equality \(f(Z,g(u))=u^ka(Z,u)\) holds almost everywhere under the new distribution
\(q^*\) as well.
Suppose also that \(\mu^*(u):=E_{Z\sim q^*}[a(Z,u)]\) exists and is analytic.
Then, setting \(d^*(u):=\mu^*(u)-u^k\), we have

\[
 K^*\circ g=u^k\mu^*,\qquad \delta^*\circ g=u^kd^*(u).
\]

Indeed, the first identity follows by taking the expectation of the factorization, and the second by
subtracting \(K\circ g=u^{2k}\).
The quantity \(\delta^*\) is the difference between the new and old expected losses, and \(d^*(u)\)
is obtained from it by removing the factor \(u^k\).
\end{proposition}

Next we give conditions under which the assumptions of Proposition~\ref{prop:3.1} hold and,
moreover, \(d^*(u)\) is divisible by \(u^k\).
Write the zero set of \(K\) as \(W_0=\{w\in\mathcal W:K(w)=0\}\), and consider the following three
conditions on the new distribution.

\begin{enumerate}
\setlength{\labelsep}{0pt}
\renewcommand{\makelabel}[1]{#1}
\item[\textbf{(C1) Absolute continuity.}]\enspace \(q^*\ll q\).
That is, every event of probability \(0\) under \(q\) also has probability \(0\) under \(q^*\).
\item[\textbf{(C2) Analyticity under the new distribution.}]\enspace \(w\mapsto f(\cdot,w)\) is an
analytic function with values in \(L^{s^*}(q^*)\).
Here \(s^*\ge1\) is a constant.
\item[\textbf{(C3) Loss domination.}]\enspace In a neighborhood of \(W_0\), we have
\(|K^*(w)|\le c_0K(w)\) for some constant \(c_0\).
\end{enumerate}

Condition (C1) lets us use, under the new distribution, the equality \(f=u^ka\), which holds almost
everywhere under the old distribution.
Condition (C2) makes expectations under the new distribution analytic functions.
Condition (C3) requires that, near \(W_0\), the expected loss under the new distribution vanish at
least as fast as the expected loss under the old distribution, in the sense that \(|K^*|\le c_0K\).

\begin{proposition}[Common representation]
\label{prop:3.2}%
Fix a chart on which the standard form \(K\circ g=u^{2k}\), \(f(Z,g(u))=u^ka(Z,u)\),
\(E_{Z\sim q}[a(Z,u)]=u^k\) holds under the old distribution (shrinking the chart if necessary so
that its image lies in the neighborhood of \(W_0\) in (C3) and the expansions of Appendix C converge
on it).

\begin{enumerate}
\item[(i)] Under (C1) and (C2), there is an \(L^{s^*}(q^*)\)-valued analytic function
\(a^*(\cdot,u)\) on the same chart.
For each \(u\), we have, \(q^*\)-almost everywhere, \(f(Z,g(u))=u^ka^*(Z,u)\) and
\(a^*(Z,u)=a(Z,u)\).
The function \(\mu^*(u)=E_{Z\sim q^*}[a^*(Z,u)]\) is analytic, and Proposition~\ref{prop:3.1} gives
\(K^*\circ g=u^k\mu^*\), \(\delta^*\circ g=u^kd^*(u)\), and \(d^*(u)=\mu^*-u^k\).

\item[(ii)] Under the additional condition (C3), there is an analytic function \(R\) on the chart
such that

\[
 K^*\circ g(u)=u^{2k}\{1+R(u)\},\qquad |1+R(u)|\le c_0.
\]

Consequently \(d^*(u)=u^kR\) and \(\delta^*\circ g=u^{2k}R\), and at points where \(K\circ g\ne0\)
we have \(R=(K^*\circ g)/(K\circ g)-1\).
Since \(R\) is analytic on the whole chart, its value is also determined at points where
\(K\circ g=0\).
In particular, take one coordinate \(u_1\) and write \(u=(u_1,v)\).
Then the restriction to \(\{u_1=0\}\), \(R(0,v)\), is determined and bounded.
If we also know \(K^*\ge0\), then \(-1\le R\le c_0-1\).

\item[(iii)] Conversely, suppose that finitely many charts cover a neighborhood of \(W_0\), that
\(K^*\circ g=u^{2k}(1+R)\) on each chart, and that \(R\) is bounded on each.
Then (C3) holds.
\end{enumerate}
\end{proposition}

We give the proof in Appendix C. For (i), we expand \(f\circ g=\sum_\alpha c_\alpha u^\alpha\) as a
power series in \(u\) and use (C1) to show that its coefficients are the same functions under \(q\)
and under \(q^*\).
Under the old distribution, divisibility by \(u^k\) is equivalent to \(c_\alpha=0\) for every
multi-index \(\alpha\) with \(\alpha_i<k_i\) for some \(i\), so divisibility transfers to the new
distribution.
For (ii), we apply to \(K^*\circ g\) the lemma that an analytic function bounded by a constant
multiple of a monomial is divisible by that monomial.

Proposition~\ref{prop:3.2} uses the charts, prior, and Jacobian of the resolution chosen for the old
distribution without modification.
We need not choose a new resolution for the new distribution.
Combining (ii) and (iii), on a region covered by finitely many charts, the common representation
with bounded \(R\) is equivalent to (C3).

\textbf{Remark (Without (C1)).} A factorization under the new distribution does not follow
automatically from the representation under the old distribution.
For example, suppose that the old input is always \(x=0\), the new input is always \(x=1\), and the
prediction is \(a+xb\).
Then \(b\) does not appear in the loss under the old distribution but does appear under the new one.
In this case the factor obtained under the old distribution need not divide the log density ratio
under the new distribution.
This example violates (C1).
Without (C1), we directly assume the hypotheses of Proposition~\ref{prop:3.1}, namely the
factorization under the new distribution and analyticity of \(\mu^*\) (Open Problem~\ref{op:2}).

\textbf{Remark (Relation to a known argument).} For a single distribution, a known argument uses a
comparison inequality and a common factor on a resolution of another function to express \(K\) as a
monomial times a bounded coefficient \cite[Sec.~7.8]{watanabe2009}.
There, for a Gaussian mixture that fails the analyticity condition, one resolves a function \(H\)
satisfying \(K\le H\) and obtains \(K\circ g=c_1(u)u^{2k}\) with \(c_1(u)>0\).
Proposition~\ref{prop:3.2} gives a representation of the same form on a resolution for the old
distribution \(q\), for a different distribution \(q^*\) and its expected loss \(K^*\).
What we add is the transfer of the factorization to \(q^*\) by (C1), divisibility by \(u^{2k}\) via
(C3) and division, and the equivalence between the representation and (C3).
The coefficient \(1+R\) in Proposition~\ref{prop:3.2}, unlike \(c_1(u)\), may vanish.

\subsection{Leading contributions and classification by local order}

In this section we define the leading contributions and the coefficients \(R_j\) used in Section 4.
We also classify distribution changes into three types, \emph{drift}, \emph{shape}, and
\emph{higher-order}, according to whether the difference \(\delta^*\) between the new and old
expected losses vanishes to lower, the same, or higher order than \(K\) along the leading divisor
component (defined below).
Under (C1)--(C3), only shape and higher-order occur, and Section 4 treats this case.

\subsubsection*{Learning coefficient and leading contributions}

On each chart of Section 2.3, the product of the prior and the Jacobian can be written as

\[
 \varphi(g(u))\,|g'(u)|=|u^h|\,b(u),\qquad b(u)>0.
\]

Here \(g'\) is the Jacobian determinant of \(g\), and \(h=(h_1,\ldots,h_d)\) is a tuple of
nonnegative integers depending on the chart.
The learning coefficient \(\lambda\) is given by

\[
 \lambda=\min\frac{h_i+1}{2k_i}.
\]

The minimum is taken over all charts and all coordinates with \(k_i>0\).
The multiplicity \(m_{\mathrm{mult}}\) is the maximum, over charts, of the number of coordinates
within one chart attaining this minimum \cite{watanabe2009}.
The quantity \(-\lambda\) is the pole nearest the origin of the zeta function
\(\zeta(z)=\int_{\mathcal W}K(w)^z\varphi(w)\,dw\), and \(m_{\mathrm{mult}}\) is its order.

Henceforth we consider the case \(m_{\mathrm{mult}}=1\), in which each chart has at most one
coordinate attaining the minimum.
For \(m_{\mathrm{mult}}\ge2\), several coordinates attain the minimum on one chart, and the
renormalized posterior (Section 4.1) takes a different form; we do not treat this case.
On a chart with such a coordinate, we renumber the coordinates so that this coordinate is \(u_1\),
and write

\[
 u=(u_1,v),\qquad v=(u_2,\ldots,u_d).
\]

We call the hyperplane \(\{u_1=0\}\) the \emph{leading divisor component} and a pair of a chart and
its leading divisor component a \emph{leading contribution}.
For large sample sizes, the leading term of an integral with respect to the posterior arises from a
neighborhood of the leading divisor components.
We number the leading contributions \(j=1,2,\ldots\).
Even with multiplicity \(1\), there are in general several leading contributions.
The coordinates \(u\) and the exponents \(k\), \(h\) differ between leading contributions, but we
use the same letters for all of them and always write the leading coordinate as \(u_1\).
Thus the subscript \(1\) in \(u_1\) is the index of a coordinate within one chart, whereas \(j\) is
the index of a leading contribution.
In Section 4 the index \(j\) also records the orthant of the chart, so that one chart can carry
several leading contributions.

\subsubsection*{The coefficient \texorpdfstring{\(R_j\)}{R\_j}}

The function \(R\) in Proposition~\ref{prop:3.2}(ii) is determined chart by chart.
We write \(R^{(j)}\) for \(R\) on the chart of leading contribution \(j\).
Under (C1)--(C3), we define the \emph{shape coefficient} of leading contribution \(j\) as the
restriction of \(R^{(j)}\) to the leading divisor component \(\{u_1=0\}\),

\[
 R_j(v):=R^{(j)}(0,v).
\]

The coefficient \(R_j\) is a function of the coordinates remaining on the leading divisor component
of leading contribution \(j\), denoted \(v\).
The subscript \(j\) is the index of a leading contribution, not of a coordinate.
With two leading contributions there are two functions, \(R_1\) and \(R_2\) (Example 2 in Section
3.3).
By Proposition~\ref{prop:3.2}(ii), \(R_j\) is bounded.
At points where \(K\circ g\ne0\) we have \(R^{(j)}=(\delta^*\circ g)/(K\circ g)\), so \(R_j\) is the
limit, as the leading divisor component is approached, of the ratio \(\delta^*/K\) of the difference
between the new and old expected losses to the expected loss under the old distribution.
When \(\delta^*\equiv0\), we have \(R_j=0\).
Without (C1)--(C3), we assume the existence and boundedness of this limit (Assumption A2 in Section
4.3).

The coefficient \(R_j\) is defined as a limit.
At finite sample sizes the posterior puts weight on points off the leading divisor component, and
there the value of the ratio \(\delta^*/K\) generally differs from \(R_j\).
We do not prove here that this difference is negligible.
We include it in Assumption A3 of Section 4 (Open Problem~\ref{op:3}).

\subsubsection*{Classification by local order}

We now compare the orders to which \(\delta^*\) and \(K\) vanish, including the case without (C3).
Under the assumptions of Proposition~\ref{prop:3.1} (under (C1) and (C2), by
Proposition~\ref{prop:3.2}(i)), we have \(\delta^*\circ g=u^kd^*(u)\).
On leading contribution \(j\), suppose that \(d^*(u)\) is not identically \(0\), and let
\(u_1^{\tau}\) be the highest power of \(u_1\) dividing \(d^*(u)\).
That is,

\[
 d^*(u)=u_1^{\tau}\,\tilde d(u),
\]

\noindent where \(\tilde d\) is analytic and not identically \(0\) on the leading divisor component
\(\{u_1=0\}\).
In the leading coordinate \(u_1\), the order of \(\delta^*\circ g\) is \(k_1+\tau\) and that of
\(K\circ g\) is \(2k_1\).
According to their ratio

\[
 \gamma_j:=\frac{k_1+\tau}{2k_1},
\]

\noindent we classify leading contribution \(j\) as follows.

\begin{itemize}
\item \textbf{drift}\enspace \(\gamma_j<1\) (\(\tau<k_1\)).
Near the leading divisor component, \(\delta^*\) vanishes to lower order than \(K\).
\item \textbf{shape}\enspace \(\gamma_j=1\) (\(\tau=k_1\)).
\(\delta^*\) and \(K\) vanish to the same order.
\item \textbf{higher-order}\enspace \(\gamma_j>1\) (\(\tau>k_1\)).
\(\delta^*\) vanishes to higher order than \(K\).
\end{itemize}

This classification describes how the magnitude of \(m\delta^*\) scales with \(n\) at fixed
\(t_n(w):=nK(w)\), the scale on which the renormalized posterior is defined (Section 4.1).
On the chart, \(t_n=n\,u_1^{2k_1}(v^{k'})^2\) (\(v^{k'}:=u_2^{k_2}\cdots u_d^{k_d}\)), so rewriting
\(\delta^*\circ g=u_1^{k_1+\tau}v^{k'}\tilde d\) in terms of \(t_n\) gives

\[
 m\,\delta^*\circ g=\rho_n\,n^{1-\gamma_j}\,t_n^{\gamma_j}\,\widetilde R_j,\qquad
 \widetilde R_j:=\sigma\,\frac{v^{k'}\,\tilde d(u)}{|v^{k'}|^{2\gamma_j}},\qquad \rho_n=\frac mn.
\]

Here \(\sigma\) is the sign of \(u_1^{k_1+\tau}\).
Since \(t_n\) carries no information on the sign of \(u^k\), we include the sign in the coefficient
(in Section 4, in the empirical process).
The coefficient \(\widetilde R_j\) collects the powers of the coordinates other than \(u_1\) and the
factor \(\tilde d\).
Hence, at fixed \(t_n>0\) and at fixed remaining coordinates \(v\) at which \(\widetilde R_j\) has a
finite nonzero limit as \(u_1\to0\), \(m\delta^*\circ g\) is of order \(n^{1-\gamma_j}\): it grows
for drift, is of order one for shape, and decays at the rate \(n^{-(\gamma_j-1)}\) for higher-order.
This local factor alone does not give the rate of a posterior expectation: \(\gamma_j\) is
determined only by the order in the leading coordinate \(u_1\), \(\widetilde R_j\) need not be
bounded and may vanish at some points, and the integral over \(v\) must be examined separately.

\subsubsection*{What happens under (C1)--(C3)}

Under (C1)--(C3), Proposition~\ref{prop:3.2}(ii) gives \(d^*(u)=u^kR\).
Hence \(d^*(u)\) is divisible by \(u_i^{k_i}\) in every coordinate, and in particular
\(\tau\ge k_1\).
Thus drift does not occur.
If \(R_j\) is not identically \(0\), then \(\tau=k_1\) and the contribution is shape.
In this case \(\widetilde R_j=R^{(j)}\), that is,

\[
 m\,\delta^*\circ g=\rho_n\,t_n\,R^{(j)}.
\]

If \(R_j\) is identically \(0\), then the contribution is higher-order or \(\delta^*\equiv0\).
Section 4 treats the case in which every leading contribution is shape or has \(R_j\equiv0\).

\textbf{Remark (Outside (C3)).} For drift and for higher-order contributions that violate (C3), we
give no asymptotic formula.
This would require examining the behavior of the coefficient \(\widetilde R_j\).
However, in the coordinates chosen for the old distribution, \(d^*(u)\) need not be a product of a
monomial and a function that is nowhere \(0\) (e.g., \(d^*(u)=u_1+u_2\)).
Two candidate approaches are to refine the old resolution to adapt it to \(d^*(u)\) and to resolve
the product \(K\delta^*\) directly, but we construct neither here.
Moreover, the classification above is defined using the coordinates of one resolution, and we have
not shown that it is independent of the choice of resolution (Section 6.1; Open Problem~\ref{op:1}).

\subsection{Examples}

We check Proposition~\ref{prop:3.2} and the classification of Section 3.2 on four examples.
Examples 1 and 2 are shape, Example 3 is drift, and Example 4 is higher-order.
For each example we give, in turn, the new distribution \(q^*\), the expected loss \(K^*\) and the
difference \(\delta^*\), conditions (C1)--(C3), the coefficients \(R\) and \(R_j\), and the
classification.

\subsubsection*{Setting of reduced-rank regression (Examples 1--3)}

For input \(x\in\mathbb R^2\) and output \(y\in\mathbb R^3\), consider rank-\(1\) reduced-rank
regression (RRR)

\[
 p(y\mid x,\boldsymbol a,\boldsymbol b)=\mathcal N(\boldsymbol b\boldsymbol a^{\mathsf T}x,I_3),\qquad
 \boldsymbol a\in\mathbb R^2,\quad \boldsymbol b\in\mathbb R^3.
\]

The parameter is \(w=(\boldsymbol a,\boldsymbol b)\). The old distribution is

\[
 q(x)=\mathcal N(0,I_2),\qquad q(y\mid x)=\mathcal N(0,I_3).
\]

The output is independent of the input.
Taking the reference parameter \(w_0=0\) gives \(p(y\mid x,w_0)=\mathcal N(0,I_3)=q(y\mid x)\), so
the old distribution is realizable.
The parameter set \(\mathcal W\) is a compact set containing the origin in its interior, and the
prior is a positive smooth density on it (e.g., the uniform distribution).
The log density ratio and the expected loss under the old distribution are

\[
 f(z,w)=-(\boldsymbol a^{\mathsf T}x)(\boldsymbol b^{\mathsf T}y)+\frac12\lVert\boldsymbol b\rVert^2(\boldsymbol a^{\mathsf T}x)^2,\qquad
 K(w)=\frac12\lVert\boldsymbol a\rVert^2\lVert\boldsymbol b\rVert^2.
\]

The zero set of \(K\) is \(\{\boldsymbol a=0\}\cup\{\boldsymbol b=0\}\).

Near \(\boldsymbol a=0\), we use coordinates that separate \(\boldsymbol a\) into magnitude and
direction.
For example, setting \(\boldsymbol a=(u_1,u_1v)\) (\(u_1\) represents the magnitude and \(v\) the
direction) gives

\[
 K=\frac12u_1^2(1+v^2)\lVert\boldsymbol b\rVert^2,
\]

\noindent which, on the region \(\boldsymbol b\ne0\), is \(u_1^2\) times a positive function.
The Jacobian of this change of coordinates is \(|u_1|\), so in the notation of Section 3.2 we have
\(k_1=1\), \(h_1=1\), and \((h_1+1)/(2k_1)=1\).
Similarly, near \(\boldsymbol b=0\), separating \(\boldsymbol b\) into magnitude and direction gives
a Jacobian equal to the magnitude raised to the power \(2\), and the corresponding value is
\((2+1)/2=3/2\).
Hence the learning coefficient is \(\lambda=1\) and the multiplicity is \(m_{\mathrm{mult}}=1\)
\cite{aoyagi2005}, and the leading divisor component is \(\{u_1=0\}\), that is, the part
corresponding to \(\boldsymbol a=0\).
The coordinates remaining on the leading divisor component are the direction of \(\boldsymbol a\),
\(v\), and \(\boldsymbol b\).

\subsubsection*{Example 1: input covariance multiplied by a constant (shape, constant \texorpdfstring{\(R\)}{R})}

Let the new distribution be \(q^*(x)=\mathcal N(0,cI_2)\) (\(c>0\)) and \(q^*(y\mid x)=q(y\mid x)\).
Only the input distribution changes.
Then

\[
 K^*=\frac c2\lVert\boldsymbol a\rVert^2\lVert\boldsymbol b\rVert^2=cK,\qquad \delta^*=(c-1)K.
\]

Since \(|K^*|\le cK\), (C3) holds with \(c_0=c\).
The function \(R\) in Proposition~\ref{prop:3.2}(ii) is the constant \(c-1\), and \(R_j=c-1\) on
every leading contribution.
If \(c\ne1\), the example is shape; if \(c=1\), the two distributions coincide and
\(\delta^*\equiv0\).
We check (C1) and (C2) together in Example 2.

\subsubsection*{Example 2: input covariance varying with direction (shape, nonconstant \texorpdfstring{\(R\)}{R})}

Let the new distribution be \(q^*(x)=\mathcal N(0,\Sigma^*)\) and \(q^*(y\mid x)=q(y\mid x)\), where
\(\Sigma^*\) is positive definite.
Then

\[
 K^*=\frac12\lVert\boldsymbol b\rVert^2\,\boldsymbol a^{\mathsf T}\Sigma^*\boldsymbol a,\qquad
 \delta^*=\frac12\lVert\boldsymbol b\rVert^2\,\boldsymbol a^{\mathsf T}(\Sigma^*-I_2)\boldsymbol a.
\]

We check the conditions.
The old and new distributions are both nondegenerate Gaussian distributions, so (C1) holds.
The function \(f\) is polynomial in the parameters with coefficients polynomial in \((x,y)\).
All moments of a Gaussian distribution are finite, so (C2) holds.
Let the smallest and largest eigenvalues of \(\Sigma^*\) be \(\lambda_{\min}\) and
\(\lambda_{\max}\).
Then \(\lambda_{\min}K\le K^*\le\lambda_{\max}K\), so (C3) holds with \(c_0=\lambda_{\max}\).
We do not require a bounded ratio of the new and old densities.

Where \(K\ne0\), the function \(R\) in Proposition~\ref{prop:3.2}(ii) is

\[
 R=\frac{K^*}{K}-1=\frac{\boldsymbol a^{\mathsf T}\Sigma^*\boldsymbol a}{\lVert\boldsymbol a\rVert^2}-1.
\]

This depends only on the direction of \(\boldsymbol a\), and as a function of \(\boldsymbol a\) it
has no determined value at \(\boldsymbol a=0\).
In the coordinates \(\boldsymbol a=(u_1,u_1v)\) we have

\[
 R=\frac{\Sigma^*_{11}+2\Sigma^*_{12}v+\Sigma^*_{22}v^2}{1+v^2}-1,
\]

\noindent which is analytic and bounded, including at \(u_1=0\), as Proposition~\ref{prop:3.2}(ii)
states.

This example has two leading contributions.
The coordinates \(\boldsymbol a=(u_1,u_1v)\) represent only directions with \(a_1\ne0\), so for the
remaining directions we use another chart, \(\boldsymbol a=(u_1v,u_1)\) (to remove the overlap, it
suffices to restrict both to \(|v|\le1\)).
Call the first leading contribution \(1\) and the second leading contribution \(2\).
Since the above expression does not depend on \(u_1\), we have

\[
 R_1(v)=\frac{\Sigma^*_{11}+2\Sigma^*_{12}v+\Sigma^*_{22}v^2}{1+v^2}-1,\qquad
 R_2(v)=\frac{\Sigma^*_{11}v^2+2\Sigma^*_{12}v+\Sigma^*_{22}}{1+v^2}-1.
\]

Both express the function of the direction of \(\boldsymbol a\),
\(\boldsymbol a^{\mathsf T}\Sigma^*\boldsymbol a/\lVert\boldsymbol a\rVert^2-1\), in the coordinate
\(v\) of the respective chart.
Unless \(\Sigma^*\) is a constant multiple of \(I_2\), the function \(R_j\) varies with \(v\).
When \(\Sigma^*\ne I_2\), the function \(R_j\) is not identically \(0\), and the example is shape.

When \(\Sigma^*\) is not a constant multiple of \(I_2\), \(R_j\) is not constant, and the corollary
for constant \(R_j\) (Corollary~\ref{cor:4.3}) does not apply.
Section 5 uses this example to design the numerical comparison.
In the setting of Section 5.1 (isotropic old inputs and prior), after averaging also over the old
sample, \(E_{D_n,D_m^*}[C]\), whenever finite, coincides with its value when \(\Sigma^*\) is
replaced by \(\bar cI_2\) (\(\bar c=\operatorname{tr}(\Sigma^*)/2\)).
Finiteness of \(E_{D_n,D_m^*}[C]\) remains open (Open Problem~\ref{op:5}).
The effect of a nonconstant \(R_j\) appears in the coefficient of \(\rho^2\) in \(E_{D_n,D_m^*}[V]\)
(Section 5.2).

\subsubsection*{Example 3: change in the output mean (drift, (C3) fails)}

Let the new distribution be \(q^*(x)=q(x)=\mathcal N(0,I_2)\) and
\(q^*(y\mid x)=\mathcal N(M^*x,I_3)\), where \(M^*\) is a \(3\times2\) matrix not equal to \(0\).
This time the input distribution does not change, and the conditional distribution does.
Then

\[
 \delta^*=-\boldsymbol b^{\mathsf T}M^*\boldsymbol a,\qquad K^*=K-\boldsymbol b^{\mathsf T}M^*\boldsymbol a.
\]

Conditions (C1) and (C2) hold for the same reasons as in Example 2.
In contrast, in the magnitude \(u_1\) of \(\boldsymbol a\), \(\delta^*\) has order \(1\) and \(K\)
order \(2\).
Hence there is no constant \(c_0\) such that \(|K^*|\le c_0K\) near \(\boldsymbol a=0\), and (C3)
fails.
The expected loss \(K^*\) also takes negative values.
In the notation of Section 3.2, \(k_1=1\) and \(\tau=0\), and

\[
 \gamma_j=\frac{1+0}{2}=\frac12,
\]

\noindent so the contribution is drift.
The ratio \(\delta^*/K\) becomes unbounded as the leading divisor component is approached, and
\(R_j\) is not defined.
The coefficient \(\boldsymbol b^{\mathsf T}M^*\boldsymbol a\) is \(0\) in some directions.
As noted in Section 3.2, the coefficient need not differ from \(0\) at every point of the leading
divisor component.

\subsubsection*{Example 4: a higher-order example}

We construct, with another model, a higher-order example that satisfies (C1)--(C3).
Let the input be \(x=(x_0,x_1,x_2)\in\mathbb R^3\), the output \(y\in\mathbb R\), and the parameter
\(w=(a,b)\in\mathbb R^2\), and take the learning model

\[
 p(y\mid x,a,b)=\mathcal N\bigl(b^2(x_0+ax_1)+b^6x_2,\,1\bigr).
\]

The old distribution is \(q(x)=\mathcal N(0,I_3)\), \(q(y\mid x)=\mathcal N(0,1)\), which is
realizable at \(b=0\).
The new distribution is \(q^*(x)=q(x)\), \(q^*(y\mid x)=\mathcal N(\mu x_2,1)\) (\(\mu\ne0\)).
The set \(\mathcal W\) is a compact rectangle containing the origin in its interior, and the prior
is a positive smooth density on it (e.g., the uniform distribution).
Then

\[
 K=\frac12b^4(1+a^2+b^8),\qquad \delta^*=-\mu b^6.
\]

Since \(K\) is \(b^4\) times a positive function, no change of coordinates is needed, and the
leading divisor component is \(\{b=0\}\).
For \(b\) we have \(2k=4\) and \(h=0\), so \(\lambda=(0+1)/4=1/4\) and \(m_{\mathrm{mult}}=1\).

Conditions (C1) and (C2) hold for the same reasons as in Example 2.
For (C3), \(K\ge\tfrac12b^4\) gives \(|\delta^*|=|\mu|b^6\le2|\mu|b^2K\), so on \(|b|<1\) we can
take \(|K^*|\le c_0K\) with \(c_0=1+2|\mu|\).
The function \(R\) in Proposition~\ref{prop:3.2}(ii) is

\[
 R=\frac{\delta^*}{K}=\frac{-2\mu b^2}{1+a^2+b^8},
\]

\noindent and on the leading divisor component \(\{b=0\}\) we have \(R_j=0\).
In \(b\), \(\delta^*\) has order \(6\) and \(K\) order \(4\), so \(\gamma_j=6/4=3/2\), and the
example is higher-order.
This example shows one instance of higher-order.
We do not treat higher-order cases that violate (C3).

\subsubsection*{Remarks on the examples}

The above are calculations of the expected losses and their local form.
Applying the results of Section 4 to these settings requires separate verification of Assumptions
A0--A5.
In particular, with a noncompact Gaussian prior as in Section 5, we need control of the factors and
moments under both distributions, the tails of posterior integrals, and the nonleading contributions
and remainders (Open Problem~\ref{op:5}).

%% file: sec4.tex
\setcounter{section}{3}
\section{Asymptotic analysis of shape}

In this section we derive the leading terms of \(E_{D_n,D_m^*}[C]\) and \(E_{D_n,D_m^*}[V]\) when
all leading contributions are of shape type, including contributions with \(R_j=0\).
Under Assumptions A0--A5, these leading terms are \eqref{eq:4.11} and \eqref{eq:4.12}
(Claim~\ref{claim:4.2}).
The formulas involve more than the mean of \(R\).
In the regular case, the additional terms in \eqref{eq:4.11} vanish or reduce to the mean (Section
4.5).
The isotropic example of Section 5 has a noncompact prior and so lies outside A0; if the same
limiting formulas hold for it, its symmetry gives the same reduction (Section 5.2).
In both cases the dependence on more than the mean appears in \eqref{eq:4.12}.
If \(R_j\) equals the same constant \(\bar R\) on all leading contributions, the effect of \(R\)
reduces to the factor \((1+\bar R)\) (Corollary~\ref{cor:4.3}).

The analysis has two steps, both at inverse temperature \(\beta=1\).
We first prove identities within the renormalized posterior (Sections 4.1 and 4.2,
Proposition~\ref{prop:4.1}; the proof is in Appendix E).
We then connect them to finite-sample quantities averaged over the data (Section 4.3).
We state this second step as Claim~\ref{claim:4.2} under Assumptions A0--A5 and do not prove A3--A5
from the learning model.
Section 4.4 treats the case of constant \(R_j\), Section 4.5 the regular case, and Section 4.6 the
notation using temperature derivatives.

\subsection{Renormalized posterior and notation}

In this section we define the renormalized posterior used in the analysis of Section 4, together
with the quantities \(X_{\mathrm{ren}}\) and \(Y_{\mathrm{ren}}\) and the fluctuation coefficients
built on it.
The renormalized posterior represents the posterior at large sample sizes in a limiting form that
retains only neighborhoods of the leading contributions (Section 3.2).
Henceforth we take \(m_{\mathrm{mult}}=1\) and assume that the coefficient \(R_j\) is defined and
bounded on every leading contribution.
Even with multiplicity \(1\), there need not be a single leading contribution.

We first explain where the form of this distribution comes from.
On the chart of a leading contribution, the standard form \eqref{eq:2.5} gives

\[
 nK_n(g(u))=t_n-\sqrt{t_n}\,\xi_n(u),\qquad
 t_n=nu^{2k},\qquad
 \xi_n(u)=\frac1{\sqrt n}\sum_{i=1}^n\{u^k-a(Z_i,u)\}.
\]

This display holds where \(u^k\ge0\).
To cover the whole chart, we divide it into the orthants \(\{u:\sigma_iu_i\ge0,\ i=1,\dots,d\}\),
\(\sigma\in\{-1,1\}^d\), and on each orthant write \(f=|u^k|\cdot\sigma^ka\) with
\(\sigma^k=\prod_i\sigma_i^{k_i}\).
The display then holds on every orthant with \(\sqrt{t_n}=\sqrt n\,|u^k|\), and with \(a\) replaced
by \(\sigma^ka\) and \(u^k\) by \(|u^k|\) in \(\xi_n\).
The stochastic process \(\xi_n\) is an empirical process with mean \(0\).
Hence the posterior weight is \(\exp\{-\beta nK_n\}=\exp\{-\beta t_n+\beta\sqrt{t_n}\,\xi_n\}\).
The renormalized posterior replaces \(t_n\) by an integration variable \(t\) and \(\xi_n\) by its
limit, and retains only the leading contributions.

We now give the definition.
In Section 4 we write \(u\) for the coordinates remaining on the leading divisor component of
leading contribution \(j\) (the \(v\) of Section 3).
We partition chart overlaps to remove them and write \(\mu_j\) for the measure on the leading
divisor component determined by the prior and the Jacobian.
We write \(\xi_j(u)\) for the limit of the empirical process of the old sample (a Gaussian process;
\cite[Theorem~6.2]{watanabe2009}) restricted to the leading divisor component, and call it the
\emph{limiting empirical process of the old sample}.
Here the index \(j\) also records the orthant, so that the two sides of \(\{u_1=0\}\) are separate
leading contributions, and \(\xi_j\) is the limit of the process with the factor \(\sigma^k\)
included.
The sum over \(j\) below runs over all of them, with one common normalization \(Z_{\xi,\beta}\).
For a family of functions \(H=(H_j(t,u))_j\), we define

\[
 \langle H\rangle_\beta=\frac{1}{Z_{\xi,\beta}}
 \sum_j\int d\mu_j(u)\int_0^\infty
 H_j(t,u)t^{\lambda-1}
 \exp\{-\beta t+\beta\sqrt t\,\xi_j(u)\}\,dt,
\]
\[
 Z_{\xi,\beta}=\sum_j\int d\mu_j(u)\int_0^\infty
 t^{\lambda-1}\exp\{-\beta t+\beta\sqrt t\,\xi_j(u)\}\,dt.
\]

We call the distribution giving this expectation the \emph{renormalized posterior} and denote it by
\(\Pi_{\xi,\beta}\).
We distinguish it from the finite-sample posterior \(p_\beta(w\mid D_n)\) and its expectation
\(E_{w\mid D_n,\beta}[H]\) in Section 2.
The integration variable \(t\) corresponds to the finite-sample quantity \(t_n(w)=nK(w)\).

We note three points about this definition.
First, \(Z_{\xi,\beta}\) is common to all leading contributions; we do not normalize each
contribution separately.
The relative weights of the leading contributions are determined by \(\mu_j\) and \(\xi_j\).
If the prior is not uniform, its variation also enters the weights through \(\mu_j\).
Second, \(R_j\), \(\xi_j\), and \(\mu_j\) depend on neither \(t\) nor \(\beta\).
At finite sample sizes the corresponding quantities depend on \(t_n\) and \(n\) through the leading
coordinate \(u_1\), but in the renormalized posterior they are replaced by their values on the
leading divisor component \(u_1=0\).
The inverse temperature \(\beta\) appears only in the exponent.
Third, \(\xi_j\) and \(\xi_\ell\) for different leading contributions need not be independent, and
we retain their correlation.

We do not prove here the passage from the finite-sample posterior to this representation, including
the control of nonleading contributions and remainders.
We include it in Assumption A3 (Open Problem~\ref{op:3}).

\subsubsection*{Quantities for the old and new losses}

Throughout Section 4, unless otherwise specified, \(\langle\cdot\rangle\), \(\operatorname{Var}\),
and \(\operatorname{Cov}\) without a subscript refer to the renormalized posterior
\(\Pi_{\xi,\beta}\), and we omit the subscript at \(\beta=1\).
Suppressing the contribution index \(j\) and remaining coordinates \(u\) when convenient, we write
\(\xi=\xi_j(u)\).
In Section 4, \(R\) abbreviates \(R_j(u)\).
The function \(R(u)\) of Section 3 is defined on the whole chart, and \(R_j\) is its restriction to
the leading divisor component (Section 3.2).
We then set

\[
 X_{\mathrm{ren}}=t-\sqrt t\,\xi,\qquad
 \psi=1+R_j(u).
\]

Thus \(\psi=1+R\).
The quantity \(X_{\mathrm{ren}}\) is obtained from the representation
\(nK_n(g(u))=t_n-\sqrt{t_n}\,\xi_n(u)\) at the beginning of this section by replacing \(t_n\) and
\(\xi_n\) with \(t\) and \(\xi\).
It represents the old loss within the renormalized posterior, as distinct from the finite-sample
quantity \(nK_n(w)\).

Next we define the quantities for the new sample.
Let \(G_{j\ell}^*(u,u')\) denote the covariance kernel under the new distribution on the leading
divisor components.
Assumption A5 (Section 4.3) states its relation to finite-sample quantities, and the remark at the
end of this section gives a candidate explicit form.
We use a stochastic process with mean \(0\), \(\xi^*=(\xi_j^*(u))_j\), which we call the
\emph{new-sample process}, that is independent of the limiting empirical process of the old sample
and has covariance kernel \(G^*\).
That is,

\[
 G_{j\ell}^*(u,u')
 =E_{\xi^*}[\xi_j^*(u)\xi_\ell^*(u')].
\]

Here \(E_{\xi^*}\) is expectation over the new-sample process. Using this \(\xi^*\), we set

\[
 Y_{\mathrm{ren}}=\rho t\psi-\sqrt{\rho t}\,\xi_j^*(u).
\]

The quantity \(Y_{\mathrm{ren}}\) corresponds to the new loss \(mK_m^*(w)\) within the renormalized
posterior.
For a shape contribution, \(mK^*\circ g=\rho_n\,t_n\{1+R^{(j)}\}\) (Section 3.2).
Hence the first term \(\rho t\psi\) corresponds to the expected loss under the new distribution, and
the second term to the fluctuation of the new sample.

\subsubsection*{Fluctuation coefficients}

Besides \(\lambda\), the coefficients of the asymptotic formulas involve quantities that represent
fluctuations due to the empirical processes.
We call them \emph{fluctuation coefficients}.
We define in turn the coefficients \(\nu^H\), \(\kappa_H\), and \(\kappa^H\) for the old sample and
the coefficient \(\nu^*\) for the new sample.

The coefficient \(\nu^H\) is half the posterior mean of \(\sqrt t\,\xi\) weighted by a function
\(H\).
By \eqref{eq:4.8} in Section 4.2, we have
\(\langle tH\rangle=\lambda\langle H\rangle+\nu_\xi^H(1)\).
That is, \(\nu_\xi^H(1)\) represents the deviation of the posterior mean of \(t\) weighted by \(H\)
from \(\lambda\langle H\rangle\).
The coefficient \(\nu^{\psi^2}(1)\) appears in \eqref{eq:4.12}, and \(\nu=\nu^1(1)\) appears in
\eqref{eq:4.15} of Corollary~\ref{cor:4.3}.
For a function \(H=H_j(u)\) that does not depend directly on \(t,\beta\), we define

\[
 \nu_\xi^H(\beta)=\frac12\langle \sqrt t\,\xi H\rangle_\beta,\qquad
 \nu^H(\beta)=E_\xi[\nu_\xi^H(\beta)].
\]

The superscript \(H\) denotes a weight.
The expectation \(E_\xi\) is over the limiting empirical process of the old sample, retaining
dependence across charts.
We write these coefficients as functions of \(\beta\), but the derivations of Section 4 use only the
values at \(\beta=1\).
Values at other temperatures and derivatives with respect to \(\beta\) are used only under the
additional conditions of Section 4.6.

The coefficient \(\kappa_H\) is a fluctuation coefficient written without temperature derivatives.
For \(H=1\), the coefficient \(\kappa_1\) appears in \eqref{eq:4.1} of Proposition~\ref{prop:4.1} as
the deviation of the variance of \(X_{\mathrm{ren}}\) from \(\lambda\).
In Lemma~\ref{lem:4.4} of Section 4.6 we show that, under additional conditions,
\((\nu_\xi^H)'(1)=-\tfrac12\operatorname{Cov}(\sqrt t\,\xi H,X_{\mathrm{ren}})=\kappa_H\), where the
prime denotes the derivative with respect to \(\beta\).
We define the coefficients without temperature derivatives by

\[
 \kappa_H=\frac14\{\langle t\xi^2H\rangle-\langle \sqrt t\,\xi H\rangle
 -\langle \sqrt t\,\xi\rangle\langle \sqrt t\,\xi H\rangle\},\qquad
 \kappa^H=E_\xi[\kappa_H],\qquad
 \kappa=\kappa^1,\qquad \nu=\nu^1(1).
\]

All posterior expectations in \(\kappa_H\) are evaluated at \(\beta=1\).
For \(H=1\), \(\nu\) is the counterpart, within the renormalized posterior, of the singular
fluctuation \cite{watanabe2010jmlr}; \(\nu^H\) is its version weighted by \(H\).

We distinguish \(\kappa_H\) and \(\kappa^H\) by the position of the index.
The subscripted \(\kappa_H\) is a quantity for a fixed limiting empirical process of the old sample,
and the superscripted \(\kappa^H=E_\xi[\kappa_H]\) is its average.
For \(\nu\), we write \(\nu_\xi^H\) for the quantity with the process fixed and \(\nu^H\) for its
average.
The quantities with the process fixed are random and vary with the limiting empirical process of the
old sample.
In particular, \(\kappa_1\) and \(\kappa_R\) in Proposition~\ref{prop:4.1} are quantities with the
process fixed, and \(\kappa\) and \(\kappa^R\) in Claim~\ref{claim:4.2} are averages.
We state Claim~\ref{claim:4.2} in terms of these fluctuation coefficients.

The coefficient \(\nu^*\) represents the variance term due to empirical fluctuation in the new data
and appears in \eqref{eq:4.12} as \(2\rho\nu^*\).
We define it by integrating the kernel \(G^*\) for the new sample under the renormalized posterior.
Let \(\Pi_\xi=\Pi_{\xi,1}\).
The double expectation \(\langle\!\langle\cdot\rangle\!\rangle\) uses two independent draws,
\((j,t,u)\) and \((\ell,t',u')\), from the same renormalized posterior over all leading
contributions; each draw consists of a contribution index, the variable \(t\), and the remaining
coordinates.
In particular, it includes terms with \(j\ne\ell\).
Define the single and double kernel integrals by

\[
 Q_{\Pi_\xi}(G^*)=
 \langle tG_{jj}^*(u,u)\rangle
 -\langle\!\langle
 \sqrt{tt'}G_{j\ell}^*(u,u')
 \rangle\!\rangle,\qquad
 \nu^*=\frac12E_\xi[Q_{\Pi_\xi}(G^*)].
\]

If \(G^*\) is a covariance kernel, then \(Q_{\Pi_\xi}(G^*)\ge0\).

\textbf{Remark (Explicit form of the kernel \(G^*\) for the new sample and correspondence with the old sample).}
In the approach starting from Proposition~\ref{prop:2.2}, we can write
\(e_Z=f_Z-K^*=u^k\{a(Z,u)-\mu^*(u)\}\) on each chart.
In this expression, unlike in the rest of Section 4, \(u\) denotes all coordinates of the chart,
including \(u_1\).
Let \(a_j\) denote the coefficients restricted to the leading divisor components, with the sign
factor \(\sigma^k\) of Section 4.1 included.
A candidate expression for the kernel is

\[
 G_{j\ell}^*(u,u')=\operatorname{Cov}_{Z\sim q^*}\bigl(a_j(Z,u),a_\ell(Z,u')\bigr).
\]

Both coefficients are evaluated at the same observation \(Z\), and we have not verified that this
restriction coincides with the kernel in A5 (Open Problems~\ref{op:2} and~\ref{op:3}).
For the covariance of \(\xi_j(u),\xi_\ell(u')\) under the old distribution, centering the
coefficients \(a_j\), \(a_\ell\) under \(Z\sim q\) gives the corresponding expression
\(\operatorname{Cov}_{Z\sim q}(a_j(Z,u),a_\ell(Z,u'))\) (cf. \cite{watanabe2009}).

\subsection{Identities within the renormalized posterior}

In this section we fix both the limiting empirical process \(\xi\) of the old sample and the
new-sample process \(\xi^*\), and prove identities satisfied within the renormalized posterior by
the quantities corresponding to \(W\), \(C\), and \(V\) (Proposition~\ref{prop:4.1}).
Fixing both processes corresponds to fixing both the old and new samples at finite sample sizes.

\begin{proposition}[Covariance and variance within the renormalized posterior]
\label{prop:4.1}%
Suppose the renormalized posterior exists, the moments appearing in the formulas below are finite,
and the boundary terms in integration by parts vanish at \(\beta=1\).
Fix both the limiting empirical process of the old sample and the new-sample process, and set

\[
 W_{\mathrm{ren}}=\operatorname{Var}(X_{\mathrm{ren}}),\qquad
 C_{\mathrm{ren}}=\operatorname{Cov}(X_{\mathrm{ren}},Y_{\mathrm{ren}}),\qquad
 V_{\mathrm{ren}}=\operatorname{Var}(Y_{\mathrm{ren}}).
\]

Then

\[
 W_{\mathrm{ren}}=\lambda+\kappa_1,
 \tag{4.1}
 \label{eq:4.1}
\]
\[
 \begin{aligned}
 C_{\mathrm{ren}}
 &=\rho\{\lambda\langle\psi\rangle
 -\lambda\operatorname{Cov}(t,R)-\kappa_1-\kappa_R\}\\
 &\quad-\sqrt\rho\operatorname{Cov}(X_{\mathrm{ren}},\sqrt t\,\xi_j^*(u)),
 \end{aligned}
 \tag{4.2}
 \label{eq:4.2}
\]
\[
 V_{\mathrm{ren}}=\rho^2\operatorname{Var}(t\psi)
 +\rho\operatorname{Var}(\sqrt t\,\xi_j^*(u))
 -2\rho^{3/2}\operatorname{Cov}(t\psi,\sqrt t\,\xi_j^*(u)).
 \tag{4.3}
 \label{eq:4.3}
\]

Also,

\[
 \operatorname{Var}(t\psi)
 =\lambda\langle\psi^2\rangle
 +2\nu_\xi^{\psi^2}(1)+\kappa_{\psi^2}+\delta(\lambda,\xi,\psi),
 \tag{4.4}
 \label{eq:4.4}
\]
\[
 \begin{aligned}
 \delta(\lambda,\xi,\psi)={}&\lambda^2\operatorname{Var}(\psi)
 +\lambda\operatorname{Cov}(\psi,\sqrt t\,\xi\psi)\\
 &+\frac14\{\langle \sqrt t\,\xi\rangle\langle \sqrt t\,\xi\psi^2\rangle
 -\langle \sqrt t\,\xi\psi\rangle^2\}.
 \end{aligned}
 \tag{4.5}
 \label{eq:4.5}
\]

Fixing the limiting empirical process of the old sample and averaging only over the new-sample
process gives

\[
 E_{\xi^*}[C_{\mathrm{ren}}]
 =\rho\{\lambda(1+\langle R\rangle)
 -\kappa_1-\kappa_R-\lambda\operatorname{Cov}(t,R)\},
 \tag{4.6}
 \label{eq:4.6}
\]
\[
 E_{\xi^*}[V_{\mathrm{ren}}]
 =\rho^2\{\lambda\langle\psi^2\rangle
 +2\nu_\xi^{\psi^2}(1)+\kappa_{\psi^2}+\delta(\lambda,\xi,\psi)\}
 +\rho Q_{\Pi_\xi}(G^*).
 \tag{4.7}
 \label{eq:4.7}
\]

\end{proposition}

Of the formulas in Proposition~\ref{prop:4.1}, Section 4.3 uses \eqref{eq:4.1}, \eqref{eq:4.6}, and
\eqref{eq:4.7}.
Equations \eqref{eq:4.2} and \eqref{eq:4.3} give the form when the new-sample process is also fixed,
and \eqref{eq:4.4} and \eqref{eq:4.5} expand \(\operatorname{Var}(t\psi)\).
The quantity \(\delta(\lambda,\xi,\psi)\) in \eqref{eq:4.5} is a symbol distinct from the expected
loss difference \(\delta^*\) of Section 2, and it equals \(0\) if \(R\) is constant
(Corollary~\ref{cor:4.3}).
Proposition~\ref{prop:4.1} concerns a single renormalized posterior over all leading contributions.
The formulas thus include the covariance due to differences in means across contributions.
The cross-covariance terms in \eqref{eq:4.2} and \eqref{eq:4.3}, namely
\(\operatorname{Cov}(X_{\mathrm{ren}},\sqrt t\,\xi_j^*(u))\) and
\(\operatorname{Cov}(t\psi,\sqrt t\,\xi_j^*(u))\), generally persist for each realization and vanish
after averaging over the new-sample process.

The proof is given in Appendix E. It rests on the following identity, obtained by integration by
parts in \(t\) at \(\beta=1\): for a function \(H\) that does not depend directly on \(t\),

\[
 \langle tH\rangle=\lambda\langle H\rangle+\frac12\langle \sqrt t\,\xi H\rangle.
 \tag{4.8}
 \label{eq:4.8}
\]

Identities of this type for the renormalized posterior are known (cf. \cite{watanabe2024recent}).

\textbf{Remark (Relation to finite samples).} The formulas of Proposition~\ref{prop:4.1} are
identities within the renormalized posterior.
They assert neither equality with the finite-sample quantities \(nK_n(w),mK_m^*(w)\) nor an
approximation to their joint law.
Passage from finite samples to the representation before averaging would require an additional
approximation covering the new sample as well (Open Problems~\ref{op:3} and~\ref{op:4}).

\subsection{Asymptotic formulas after averaging over the data}

In this section we average the identities of Proposition~\ref{prop:4.1} over the limiting empirical
process of the old sample and connect them to asymptotic formulas for the finite-sample data
averages \(E_{D_n,D_m^*}[W]\), \(E_{D_n,D_m^*}[C]\), and \(E_{D_n,D_m^*}[V]\)
(Claim~\ref{claim:4.2}).
We state the assumptions for this connection as A0--A5.
The conclusions are \eqref{eq:4.10}--\eqref{eq:4.12}, and the coefficients are not expressed in
terms of \(\lambda,\nu,\kappa\) and the mean of \(R\) alone; the present formulas also involve the
weighted \(\nu^H\) and \(\kappa^H\), the posterior covariances of \(R\), and kernel integrals for
the new sample.
Finally, we give the limit of \(A_n\) as the ratio of these leading terms (see \eqref{eq:4.13}).

\subsubsection*{Assumptions A0--A5}

We collect the conditions for Claim~\ref{claim:4.2} in Assumptions A0--A5.
The remark at the end of this section summarizes what each assumption follows from, what it does not
require, and what remains unverified.

\begin{enumerate}
\setlength{\labelsep}{0pt}
\renewcommand{\makelabel}[1]{#1}
\item[\textbf{A0 (Basic setting).}]\enspace We assume independent samples as in Section 2,
\(m/n\to\rho\in(0,\infty)\), fixed dimension, and the assumptions on \(\mathcal W\), \(f\), and
\(\varphi\) stated in Section 2.3 for the singular case (including the fundamental conditions (I)
and (II)).
The posterior exists, and the second-moment integrals required for the finite-sample quantities of
interest are finite.
\item[\textbf{A1 (Factorization and integrals under the new law).}]\enspace Assume \eqref{eq:2.5},
the standard form under the old distribution in Section 2.3.
Assume also that its factorization \(f(Z,g(u))=u^ka(Z,u)\) holds under the new distribution as well
(the hypothesis of Proposition~\ref{prop:3.1}).
The mean coefficient \(\mu^*\) under the new distribution is analytic, and the moments under both
distributions required below exist; in particular \(f(\cdot,w)\in L^2(q^*)\).
\item[\textbf{A2 (Shape and all leading contributions).}]\enspace Assume a simple pole,
\(m_{\mathrm{mult}}=1\).
We use a common normalization over all leading contributions.
Each shape coefficient \(R_j\) is bounded.
We allow more than one leading contribution (Open Problems~\ref{op:1} and~\ref{op:3}).
\item[\textbf{A3 (Approximation of the target moments).}]\enspace Express the finite-sample
posterior integrals in common coordinates.
Assume that the family of moments listed below and the products of moments entering the conclusions
converge to their counterparts under the renormalized posterior.
We also require that expectation over the old sample pass to the limit, for example by uniform
integrability extending to the required products.
The approximation includes control of contributions from charts other than the leading
contributions, replacement of coefficients by their limiting values on the leading divisor
component, localization near the leading divisor component, contributions from the region away from
it (tails), and the normalizing denominator (Open Problems~\ref{op:3} and~\ref{op:4}).
\item[\textbf{A4 (Integration by parts at fixed temperature).}]\enspace At \(\beta=1\), the boundary
terms in integration by parts in \(t\) vanish, and the integrals required for the moment expansions
are finite.
\item[\textbf{A5 (Covariance kernel under the new distribution).}]\enspace For the covariance kernel
of the centered coefficients under the new distribution, assume that \(m\) times the single and
double posterior integrals of the finite-sample kernel
\(\operatorname{Cov}_{Z\sim q^*}(f(Z,w),f(Z,w'))\) converge to the corresponding integrals of
\(\rho\sqrt{tt'}\,G^*\) and that we can interchange expectation over the old sample with this limit.
This includes kernels between different charts (Open Problems~\ref{op:2}, \ref{op:3},
and~\ref{op:4}).
\end{enumerate}

The family of moments in A3 consists of the moments appearing in the formulas of
Proposition~\ref{prop:4.1} and in its proof.
It includes, for example,

\[
 \begin{gathered}
 1,t,\sqrt t\,\xi,t^2,t\sqrt t\,\xi,t\xi^2,\quad R,\psi,\psi^2,\quad
 t\psi,t^2\psi,t^2\psi^2,\\
 t^{3/2}\xi\psi,\sqrt t\,\xi R,t\xi^2R,\sqrt t\,\xi\psi,\sqrt t\,\xi\psi^2,t\xi^2\psi^2.
 \end{gathered}
\]

A posterior covariance \(E_w[XY]-E_w[X]E_w[Y]\) contains the product of two posterior means, so its
average over the data contains, for example, \(E_{D_n}[E_w[X]E_w[Y]]\).
Weak convergence of \(E_w[X]\) and \(E_w[Y]\) separately does not give convergence of the
expectation of this product.
A3 therefore also requires joint weak convergence with uniform integrability, or an \(L^1\)
approximation that covers the required products.

\subsubsection*{Statement of the formulas}

Define the averaged coefficients by

\[
 r_1=E_\xi[\langle R\rangle],\qquad
 b_R=E_\xi[\operatorname{Cov}(t,R)],\qquad
 p_2=E_\xi[\langle\psi^2\rangle],\qquad
 d_\psi=E_\xi[\delta(\lambda,\xi,\psi)].
\]

Thus \(r_1\) is the posterior mean of \(R\), \(b_R\) the posterior covariance of \(t\) and \(R\),
\(p_2\) the posterior mean of \(\psi^2\), and \(d_\psi\) the correction term in \eqref{eq:4.5}, each
averaged over the limiting empirical process of the old sample.
In \(d_\psi\), the letter \(d\) is unrelated to the dimension \(d\).
The coefficient \(r_1\) is weighted by the renormalized posterior and in general differs from the
average of \(R\) with respect to the measures \(\mu_j\) alone.

\begin{claim}[Averaged asymptotic formulas under A0--A5]
\label{claim:4.2}%
Under Assumptions A0--A5, suppose that the limiting coefficients appearing in
\eqref{eq:4.10}--\eqref{eq:4.12} (the coefficients \(r_1,b_R,p_2,d_\psi\) defined just above and the
fluctuation coefficients of Section 4.1) are well defined.
Then

\[
 E_{D_n,D_m^*}[W]=\lambda+\kappa+o(1),
 \tag{4.10}
 \label{eq:4.10}
\]
\[
 E_{D_n,D_m^*}[C]=\rho\{\lambda(1+r_1)-\kappa-\kappa^R
 -\lambda b_R\}+o(1),
 \tag{4.11}
 \label{eq:4.11}
\]
\[
 E_{D_n,D_m^*}[V]=\rho^2\{\lambda p_2+2\nu^{\psi^2}(1)
 +\kappa^{\psi^2}+d_\psi\}+2\rho\nu^*+o(1).
 \tag{4.12}
 \label{eq:4.12}
\]
\end{claim}

\emph{Derivation under A0--A5.} If A3--A5 allow passage of the finite-sample target moments, their
products, and the kernel integrals to the renormalized posterior, we need only average
\eqref{eq:4.1}, \eqref{eq:4.6}, and \eqref{eq:4.7} of Proposition~\ref{prop:4.1} over the limiting
empirical process of the old sample.
Substituting the definitions of the fluctuation coefficients at fixed temperature gives
\eqref{eq:4.10}--\eqref{eq:4.12}.

We explain what Claim~\ref{claim:4.2} means.
Equations \eqref{eq:4.11}--\eqref{eq:4.12} are not expressed in terms of \(\lambda,\nu,\kappa\)
alone.
They involve the weighted \(\nu^H,\kappa^H\), posterior covariances, \(\delta(\lambda,\xi,\psi)\),
and integrals of the kernel for the new sample.
That is, not only the mean of \(R\), \(r_1\), but also correction terms such as the posterior
covariance \(b_R\) enter.
The relative weights of the leading contributions depend on \(\mu_j\), which includes the prior.
Hence the shape of the prior also enters these coefficients through \(\mu_j\).

\subsubsection*{The limit of \texorpdfstring{\(A_n\)}{A\_n}}

We consider the limit of \(A_n\) defined in Section 2.1.
The quantity \(A_n\) is the correlation between the posterior-centered old and new losses
(Proposition~\ref{prop:2.1}).
Under the assumptions of Claim~\ref{claim:4.2}, if the denominator below is positive, then

\[
 A_n\longrightarrow
 \frac{\rho\{\lambda(1+r_1)-\kappa-\kappa^R-\lambda b_R\}}
 {\sqrt{(\lambda+\kappa)
 [\rho^2\{\lambda p_2+2\nu^{\psi^2}(1)+\kappa^{\psi^2}+d_\psi\}+2\rho\nu^*]}}.
 \tag{4.13}
 \label{eq:4.13}
\]

The right-hand side is the ratio formed from the leading terms of \eqref{eq:4.10}--\eqref{eq:4.12}.

\textbf{Remark (Status of A0--A5).} The derivation above assumes integration by parts at fixed
temperature, the approximations, and passage to expectations over the data.
Assumptions A0--A5 make explicit the integral conditions needed for this derivation.
Stating these assumptions does not provide sufficient conditions that can be verified on the
learning model.
In particular, the finite-sample bounds needed to derive A3--A5 from analyticity and moment
conditions on the learning model are not complete.
An \(o_p(1)\) remainder in probability alone does not give an \(o(1)\) remainder in expectation
(Open Problems~\ref{op:3} and~\ref{op:4}).
We give no general rate for the remainder \(o(1)\).
The status of each assumption is as follows.

\begin{itemize}
\item A1: Under (C1) and (C2), the factorization under the new distribution and analyticity of
\(\mu^*\) follow from Proposition~\ref{prop:3.2}(i).
We assume the required moments separately.
Without (C1) and (C2), construction of the common representation and its validity under the new
distribution require separate verification (Open Problems~\ref{op:1} and~\ref{op:2}).
\item A2: Under (C1)--(C3), existence and boundedness of \(R_j\) follow from
Proposition~\ref{prop:3.2}(ii).
Under (C1)--(C3), Proposition~\ref{prop:3.2} also gives the common representation in the shape
regime.
A general representation without (C3) remains open (Open Problem~\ref{op:1}), as does verification
of the conditions for the concrete RRR model (Open Problem~\ref{op:5}).
\item A3: A common integrable envelope for the target quantities and their products at fixed
temperature is a candidate sufficient condition, but we have not constructed one.
We claim neither a general \(O(n^{-1/2})\) approximation rate nor that the \(L^s\) condition under
the old distribution alone suffices.
\item A4: We require neither temperature derivatives nor interchange of differentiation with the
\(n\) limit.
Boundary behavior and integrability require verification for individual models (Open
Problem~\ref{op:4}).
\item A5: One may check this condition using the finite-sample Proposition~\ref{prop:2.2}.
We do not require convergence of the entire new-sample process to a Gaussian process in function
space.
\end{itemize}

\textbf{Remark (Relation to Watanabe~\cite{watanabe2010jmlr}).} Equation \eqref{eq:4.10} concerns
only the old distribution.
Under realizability for that distribution, Watanabe~\cite[Eqs.~(32) and (35)]{watanabe2010jmlr}
gives \(E[W]=\lambda+\nu'(1)+o(1)\): the difference \(\mathrm{DIC}_2-B_tL(n)\) in
\cite{watanabe2010jmlr} equals \(2W/n\) in our notation, and Eqs.~(35) and (32) give the expansions
of the expectations of its two terms.
Section 4.6 discusses when its coefficient agrees with \eqref{eq:4.10}.

\subsection{The case of constant \texorpdfstring{\(R\)}{R}}

In this section we treat the case where \(R_j\) equals the same constant \(\bar R\) on all leading
contributions (Corollary~\ref{cor:4.3}).

\begin{corollary}[Constant shape common to all leading contributions]
\label{cor:4.3}%
In addition to the assumptions of Claim~\ref{claim:4.2}, suppose that \(R_j\equiv\bar R\) on every
leading contribution.
Then

\[
 E_{D_n,D_m^*}[W]=\lambda+\kappa+o(1),\qquad
 E_{D_n,D_m^*}[C]=\rho(1+\bar R)(\lambda-\kappa)+o(1),
 \tag{4.14}
 \label{eq:4.14}
\]
\[
 E_{D_n,D_m^*}[V]=\rho^2(1+\bar R)^2(\lambda+2\nu+\kappa)
 +2\rho\nu^*+o(1).
 \tag{4.15}
 \label{eq:4.15}
\]
\end{corollary}

Indeed, \(b_R=0\) and \(\delta(\lambda,\xi,\psi)=0\), and it suffices to substitute
\(\nu^R=\bar R\nu^1\), \(\nu^{\psi^2}=(1+\bar R)^2\nu^1\), \(\kappa^R=\bar R\kappa\), and
\(\kappa^{\psi^2}=(1+\bar R)^2\kappa\).
The simplification does not apply if the constants differ across contributions.
Corollary~\ref{cor:4.3} and the statements derived from it in this section are conditional
consequences of Claim~\ref{claim:4.2} and inherit its unproved steps (Open Problems~\ref{op:3}
and~\ref{op:4}).

Under the conditions of Corollary~\ref{cor:4.3}, if the denominator below has a positive limit, then

\[
 A_n\longrightarrow A_\infty=
 \frac{\rho(1+\bar R)(\lambda-\kappa)}
 {\sqrt{(\lambda+\kappa)
 [\rho^2(1+\bar R)^2(\lambda+2\nu+\kappa)+2\rho\nu^*]}}.
 \tag{4.16}
 \label{eq:4.16}
\]

When the limiting denominator is positive, the sign of \(A_\infty\) is the sign of
\((1+\bar R)(\lambda-\kappa)\).
In regular models \(\lambda-\kappa=d/2>0\).
Our assumptions do not imply that \(\lambda-\kappa\) is positive in singular models.

When \(1+\bar R\ne0\), comparison with other coefficients held fixed shows that as
\(\nu^*/\{\rho(1+\bar R)^2\}\) increases, \(|A_\infty|\) is nonincreasing.
The decrease need not be strict, for example when the numerator vanishes.
Changing the new distribution can change both \(\bar R\) and \(\nu^*\), so this comparison does not
imply monotonicity in \(\bar R\) alone.

We consider two special cases, \(q^*=q\) and \(\bar R=0\).
In the case \(q^*=q\) we have \(R=0\), the kernels and coefficients for the two distributions
coincide (for the kernels, see the remark in Section 4.1 on the candidate kernel for the new sample
and the corresponding covariance for the old sample), and Gaussian integration by parts in \(\xi\)
gives \(\nu^*=\nu\), provided that \(\xi\) is a Gaussian process with covariance
\(\operatorname{Cov}_{Z\sim q}(a_j(Z,u),a_\ell(Z,u'))\) and that the integrals involved are finite.
By contrast, \(R=0\) constrains the leading coefficient of the expected loss difference alone.
It need not make the fluctuations under the new and old distributions identical. If we assume only
\(R=0\), we therefore retain \(\nu^*\).

The condition \(\bar R=0\) extends beyond \(\delta^*\equiv0\).
Under (C1)--(C3), it also includes the case where \(R\) in Proposition~\ref{prop:3.2}(ii) vanishes
on the leading divisor components of all leading contributions.
Example 4 of Section 3.3 is such a case.
Corollary~\ref{cor:4.3} then gives

\[
 E_{D_n,D_m^*}[C]=\rho(\lambda-\kappa)+o(1),\qquad
 E_{D_n,D_m^*}[V]=\rho^2(\lambda+2\nu+\kappa)+2\rho\nu^*+o(1).
\]

The leading term of \(E_{D_n,D_m^*}[C]\) agrees with that in the case \(q^*=q\).
That of \(E_{D_n,D_m^*}[V]\) differs from the case \(q^*=q\) only in its last term, where \(\nu^*\)
replaces \(\nu\).

\textbf{Remark (Interpretation of the sign and degenerate denominators).} We do not assume
\(1+\bar R>0\) in general, and \(\bar R<0\) alone does not imply a sign reversal. Even at
\(\bar R=-1\), a positive limiting denominator gives \(A_n\to0\).
If the denominator also vanishes, or if the leading variance term degenerates, the leading terms
alone do not determine the limiting correlation.
If the finite-sample denominator vanishes, \(A_n\) itself is undefined.

\subsection{The regular case}

Under (C1) and (C2), in the regular case of Section 2.3, we have \(\lambda=d/2\) and
\(m_{\mathrm{mult}}=1\) \cite{watanabe2009}, and (C3) is equivalent to \(\nabla K^*(w_0)=0\), which
Section 2.3 assumes.
On the leading divisor component,

\[
 R_j=\frac{v^{\mathsf T}I^*v}{v^{\mathsf T}Iv}-1,
\]

\noindent where \(v\) is the direction.
This is nonconstant unless \(I^*\) is a scalar multiple of \(I\), so we use Claim~\ref{claim:4.2}
rather than Corollary~\ref{cor:4.3}.
The renormalized posterior is a Gaussian law, and computing with it (Appendix B.2) gives
\(\kappa=\kappa^R=0\), \(b_R=0\), \(2\nu^*=\operatorname{tr}(I^{-1}J^*)\), and
\(r_1=\bar r:=\operatorname{tr}(I^{-1}I^*)/d-1\).
Hence, under the assumptions of Claim~\ref{claim:4.2}, the leading terms in
\eqref{eq:4.10}--\eqref{eq:4.12} agree with \eqref{eq:2.3}, and the right-hand side of
\eqref{eq:4.13} agrees with that of \eqref{eq:2.4}.

\subsection{Relation to the notation using temperature derivatives}

This section relates the fluctuation coefficients \(\kappa^H\), defined in Section 4.1 without
temperature derivatives, to the notation that writes them as derivatives with respect to the inverse
temperature.
The conclusion is Lemma~\ref{lem:4.4}: under additional conditions, \((\nu^H)'(1)=\kappa^H\).
Claim~\ref{claim:4.2}, Corollary~\ref{cor:4.3}, and \eqref{eq:4.16} can then be rewritten in the
derivative notation.
Claim~\ref{claim:4.2} does not assume these additional conditions.

\begin{lemma}[Identification within the renormalized posterior]
\label{lem:4.4}%
Suppose the renormalized posterior of Section 4.1 is defined in a neighborhood of \(\beta=1\).
We call the following two conditions B\(_\beta\): (i) the normalizing integral and
\(\nu_\xi^H(\beta)\) are differentiable and differentiation under the integral is valid; (ii)
\(E_\xi\) and differentiation can be interchanged.
Under B\(_\beta\)(i),

\[
 (\nu_\xi^H)'(1)=-\frac12\operatorname{Cov}(\sqrt t\,\xi H,X_{\mathrm{ren}})=\kappa_H.
\]

If B\(_\beta\)(ii) also holds, then

\[
 (\nu^H)'(1)=E_\xi[(\nu_\xi^H)'(1)]=\kappa^H.
 \tag{4.17}
 \label{eq:4.17}
\]
\end{lemma}

\begin{proof}
Differentiating the normalizing integral of the renormalized posterior gives
\((\nu_\xi^H)'(1)=-\operatorname{Cov}(\sqrt t\,\xi H,X_{\mathrm{ren}})/2\).
Using \eqref{eq:4.8} and \eqref{eq:4.9} (the latter in Appendix E) to express
\(\langle t\sqrt t\,\xi H\rangle\) and
\(\langle X_{\mathrm{ren}}\rangle=\lambda-\langle \sqrt t\,\xi\rangle/2\) gives the defining
expression for \(\kappa_H\).
The last equality uses the additional condition for interchanging differentiation and expectation.
\end{proof}

Condition B\(_\beta\) is an additional condition imposed only to differentiate integrals under the
renormalized posterior and to interchange the derivative with \(E_\xi\).
Claim~\ref{claim:4.2} does not assume it.
For example, one needs to check an integrable envelope dominating the derivative near \(\beta=1\)
(Open Problem~\ref{op:4}).
This identification neither differentiates a finite-sample asymptotic expansion nor interchanges
\(\partial_\beta\) and \(n\to\infty\).

Under the additional conditions, write \(\nu'=(\partial_\beta\nu^1)(1)\).
In Claim~\ref{claim:4.2}, Corollary~\ref{cor:4.3}, and \eqref{eq:4.16}, we can then replace
\(\kappa,\kappa^R,\kappa^{\psi^2}\) by \(\nu',(\nu^R)',(\nu^{\psi^2})'\), respectively.
For constant \(R\), for example, we obtain

\[
 E_{D_n,D_m^*}[W]=\lambda+\nu'+o(1),\qquad
 E_{D_n,D_m^*}[C]=\rho(1+\bar R)(\lambda-\nu')+o(1),
\]
\[
 E_{D_n,D_m^*}[V]=\rho^2(1+\bar R)^2(\lambda+2\nu+\nu')+2\rho\nu^*+o(1),
\]

\noindent which is the customary derivative notation (the form \(\nu'(1)\) of
Watanabe~\cite{watanabe2010jmlr}, mentioned in the remark in Section 4.3).
This provides an additional identification of the fluctuation coefficients.
We do not verify here that our \(\nu\) and \(\kappa\) coincide with the singular fluctuation of
\cite{watanabe2010jmlr} and its temperature derivative; this requires checking the conditions of
that theory in our setting.

%% file: sec5.tex
\setcounter{section}{4}
\section{Design of numerical comparisons in small-scale reduced-rank regression}

This section gives a design for numerical comparisons with the asymptotic formulas of Section 4.
This version reports no numerical results; Section 5.3 lists the comparisons to be carried out.

The design targets Example 2 of Section 3.3, a shape example in which \(R_j\) is not constant.
For comparison, we also use Example 1, which has a constant \(R\) common to all leading
contributions.
The comparisons concern the difference between the finite-sample quantities and the asymptotic
formulas for constant \(R\), for nonconstant \(R\), and as the sample size \(n\) varies.

In the setting of Example 2, three properties hold exactly for finite \(n\) (Section 5.2).
The isotropic RRR example is a proposed numerical check of the conditional formulas in
Claim~\ref{claim:4.2}.

Section 5.1 specifies the setting and the computational method.
Section 5.2 states the three properties and the comparison methods.
Section 5.3 summarizes the status of the comparisons.

\subsection{Model, prior, and computational method}

We use the setting of Example 2 in Section 3.3.
We first restate that setting.
We then specify the prior, the covariance of the new distribution, and the computational method,
which we choose in this section.

\subsubsection*{Distributions, model, and prior}

The old distribution is \(q(x)=\mathcal N(0,I_2)\), \(q(y\mid x)=\mathcal N(0,I_3)\), so the output
is independent of the input.
The new distribution is \(q^*(x)=\mathcal N(0,\Sigma^*)\), \(q^*(y\mid x)=q(y\mid x)\).
That is, only the input distribution changes, and the conditional output distribution is unchanged.
For input \(x\in\mathbb R^2\) and output \(y\in\mathbb R^3\), the model is rank-\(1\) reduced-rank
regression (RRR)

\[
 p(y\mid x,\boldsymbol a,\boldsymbol b)=\mathcal N(\boldsymbol b\boldsymbol a^{\mathsf T}x,I_3),\qquad
 \boldsymbol a\in\mathbb R^2,\quad \boldsymbol b\in\mathbb R^3.
\]

Taking the reference parameter \(w_0=0\) gives \(p(y\mid x,w_0)=\mathcal N(0,I_3)=q(y\mid x)\), so
the old distribution is realizable (Section 3.3).

The prior is a product of independent Gaussian distributions for \(\boldsymbol a\) and
\(\boldsymbol b\),

\[
 \varphi(\boldsymbol a,\boldsymbol b)=\varphi(\boldsymbol a)\varphi(\boldsymbol b),\qquad
 \varphi(\boldsymbol a)=\mathcal N(0,I_2),\quad
 \varphi(\boldsymbol b)=\mathcal N(0,I_3).
\]

The expected loss under the old distribution is
\(K=\lVert \boldsymbol a\rVert^2\lVert \boldsymbol b\rVert^2/2\), the learning coefficient is
\(\lambda=1\), and the multiplicity is \(m_{\mathrm{mult}}=1\) (Section 3.3).
We use the same old distribution and prior in every comparison.

\subsubsection*{Covariance of the new distribution and the coefficient \texorpdfstring{\(R\)}{R}}

We take two choices of the new input covariance \(\Sigma^*\).
The first is \(\Sigma^*=cI_2\) with \(c>0\), which corresponds to Example 1 of Section 3.3.
Then \(R\) is a constant common to all leading contributions.
The second is a positive definite, anisotropic \(\Sigma^*\), which corresponds to Example 2.
Then the shape coefficient is

\[
 R(\boldsymbol a)=\frac{\boldsymbol a^{\mathsf T}\Sigma^*\boldsymbol a}{\lVert \boldsymbol a\rVert^2}-1.
\]

The function \(R(\boldsymbol a)\) above depends only on the direction of \(\boldsymbol a\) and is
undefined at \(\boldsymbol a=0\).
The functions \(R_1(v)\) and \(R_2(v)\) of Section 3.3 are this function written in the two charts
\(\boldsymbol a=(u_1,u_1v)\) and \(\boldsymbol a=(u_1v,u_1)\).
Property 3 in Section 5.2 uses the polar angle \(\theta\) of \(\boldsymbol a\).

Below we write \(\bar c=\operatorname{tr}(\Sigma^*)/2\) and \(\bar r=\bar c-1\).
The quantity \(\bar r\) is the average of \(R(\boldsymbol a)\) over the direction of
\(\boldsymbol a\), taken uniformly in the polar angle \(\theta\).

\subsubsection*{Computational method}

We use deterministic quadrature for posterior integration.
For a fixed old sample, the conditional posterior \(p(\boldsymbol b\mid\boldsymbol a,D_n)\) of
\(\boldsymbol b\) is Gaussian, so we integrate out \(\boldsymbol b\) analytically.
We evaluate the remaining two-dimensional integral over \(\boldsymbol a\) by a product trapezoidal
rule on a uniform grid symmetric about the origin.
We compute the conditional moments of \(nK_n(w),mK_m^*(w)\) analytically with respect to
\(\boldsymbol b\) and integrate over \(\boldsymbol a\) to obtain \(W,C,V\).
The posterior is always \(p(w\mid D_n)\), based only on the old data.
We use the new data to evaluate \(mK_m^*(w)\).

To estimate expectations over the data, we repeatedly draw an old sample and an independent new
sample.
We average each of \(W,C,V\) over replicates and estimate \(A_n\) by dividing the averaged
covariance by the square root of the product of the two averaged variances.
This differs from averaging the posterior correlations across replicates.

\textbf{Remark (Noncompact prior).} In the examples of Section 3.3, the parameter set is compact and
the prior is a positive smooth density on it.
The Gaussian prior of this section is supported on a noncompact set.
The checks required by this difference are described in the remarks on the examples in Section 3.3
and in the last paragraph of Section 5.3.

\subsection{Finite-sample properties and comparison methods}

The conclusion of this subsection is as follows.
In our setting both the old inputs and the prior are isotropic, so the averaged \(C\) does not
reflect variation in \(R\) and is indistinguishable from the case of constant \(\bar r\).
Passage to the limiting coefficients is open (Open Problem~\ref{op:3}).
The nonconstancy of \(R\) appears in the variance \(V\), in its coefficient of \(\rho^2\).
Below we first state three properties that hold exactly for finite \(n\), and then describe the
comparison methods.

We fix notation.
Write \(D=D_n\).
Here \(E_w\) denotes the finite-sample posterior expectation with \(D\) fixed.
The notation \(E[C](\Sigma^*)\) denotes, for the new input covariance \(\Sigma^*\), the expectation
\(E_{D_n,D_m^*}[C]\).

\subsubsection*{Property 1: The averaged covariance equals its value with \texorpdfstring{\(\Sigma^*\)}{Sigma*} replaced by \texorpdfstring{\(\bar cI_2\)}{c-bar I2}}

Under the integrability conditions of Proposition~\ref{prop:2.2}, whenever the expectation \(E[C]\)
over both samples is finite, we have for finite \(n\) the exact identity

\[
 E[C](\Sigma^*)=E[C](\bar c I_2).
\]

Finiteness requires verification for RRR (Open Problem~\ref{op:5}).

The reason is as follows.
Through \(K^*\), the right-hand side of \eqref{eq:2.1} is linear in \(\Sigma^*\).
Isotropy of both the old inputs and the prior on \(\boldsymbol a\) makes the average over the old
sample invariant when \(\Sigma^*\) is replaced by a rotation \(O\Sigma^*O^{\mathsf T}\).
Because \(\Sigma^*\) and its rotation by a right angle average to \(\bar c I_2\), we obtain the
identity \(E[C](\Sigma^*)=E[C](\bar c I_2)\) above.
To detect corrections due to anisotropy in the averaged \(C\), either the old inputs or the prior on
\(\boldsymbol a\) must be anisotropic.

\textbf{Remark (\(C\) for individual old samples, and the limiting coefficients).} The decomposition
of \(C\) can retain angular dependence for individual old samples.
Property 1 concerns the value after averaging over the old sample.
If we can pass to the coefficients of Claim~\ref{claim:4.2}, rotational symmetry gives
\(r_1=\bar r,\ b_R=0,\ \kappa^R=\bar r\kappa\) (Open Problem~\ref{op:3}).

\subsubsection*{Property 2: The fluctuation under the new distribution splits into an isotropic part and a remainder}

The fluctuation \(\nu_n^*\) under the new distribution splits exactly, for finite \(n\), into the
sum of a part proportional to \(\bar c\), namely \(\bar c\,n s_n\), and a remainder \(r_n\) with an
upper bound.
First, corresponding to the term proportional to \(m\) in \eqref{eq:2.2}, define

\[
 \nu_n^*(\Sigma^*)=\frac n2 E_D\bigl[E_{Z\sim q^*}\bigl[\operatorname{Var}_w[f(Z,w)-K^*(w)]\bigr]\bigr].
\]

Let \(t_n=nK(w)\) and \(B=\boldsymbol b\boldsymbol a^{\mathsf T}\), and write
\(s_n=\tfrac12 E_D\bigl[\operatorname{tr}\{E_w[B^{\mathsf T}B]-E_w[B]^{\mathsf T}E_w[B]\}\bigr]\).
Here \(s_n\) depends only on the old sample and prior.
In Properties 2 and 3 we assume \(E_D\bigl[E_w[t_n^2]\bigr]<\infty\), which we do not verify for
this model (Open Problem~\ref{op:5}).
In the covariance kernel under the new distribution, rotational averaging of the term linear in
\(\Sigma^*\) gives \(\bar c\,n s_n\).
Denote the quadratic contribution by \(r_n\).
For finite \(n\) we have exactly

\[
 \nu_n^*(\Sigma^*)=\bar c\,n s_n+r_n,\qquad
 0\le r_n\le\frac{\lambda_{\max}(\Sigma^*)^2}{n}\,E_D\bigl[E_w[t_n^2]\bigr].
\]

\textbf{Identification in the limit (conditional).} Under the following three conditions,
\(\nu^*(\Sigma^*)=\bar c\,\nu\).
These conditions are needed to relate \(\nu_n^*\) to \(\nu^*\) of Section 4.1.

\begin{itemize}
\item Condition (M), a moment bound, is \(E_D\bigl[E_w[t_n^2]\bigr]=o(n)\).
We do not prove this tail bound for noncompact RRR here (Open Problem~\ref{op:5}).
\item We need the passage \(\nu_n^*(\Sigma)\to\nu^*(\Sigma)\) under A5 for \(\Sigma=\Sigma^*,I_2\)
(Open Problem~\ref{op:5}).
\item Within the renormalized posterior, \(\nu^*(I_2)=\nu\) holds under the conditions stated in
Section 4.4.
What we have not established is the passage from the finite-sample kernel to this limit, which is
part of the second condition (Open Problem~\ref{op:5}).
\end{itemize}

By condition (M), the remainder \(r_n\) in Property 2 tends to zero.
Only by combining A5 with the identification at the reference condition do we obtain \(n s_n\to\nu\)
and hence \(\nu^*(\Sigma^*)=\bar c\,\nu\).

\subsubsection*{Property 3: The coefficient of \texorpdfstring{\(\rho^2\)}{rho2} in the variance retains the anisotropy of \texorpdfstring{\(R\)}{R}}

In the variance \(V\), the coefficient of \(\rho^2\) contains, even after averaging over the old
sample, a term that depends on the difference between the two eigenvalues of \(\Sigma^*\).
Dividing the \(m^2\) term of \eqref{eq:2.2} by \(\rho_n^2\) gives the coefficient
\(E_D\bigl[\operatorname{Var}_w[t_n\psi]\bigr]\) after averaging over the old sample.
Let \(\theta\) be the polar angle of \(\boldsymbol a\), let \(\theta_0\) denote a direction of the
largest eigenvalue of \(\Sigma^*\), and let \(\varepsilon\) denote half the difference between the
eigenvalues.
Then \(\psi=1+R=\bar c+\varepsilon\cos 2(\theta-\theta_0)\), and rotational averaging gives

\[
 E_D\bigl[\operatorname{Var}_w[t_n\psi]\bigr]
 =\bar c^2 E_D\bigl[\operatorname{Var}_w[t_n]\bigr]
 +\frac{\varepsilon^2}{2}E_D\!\left[E_w[t_n^2]
       -\left|E_w[t_n e^{2i\theta}]\right|^2\right].
\]

The right-hand side can be evaluated from posterior moments given the old sample.
In the limit, if condition (M) holds, the anisotropy can remain only in this coefficient; at finite
\(n\), the remainder \(r_n\) in Property 2 can also depend on the anisotropy.

We now describe the three comparisons: constant \(R\) (Check 1), nonconstant \(R\) (Check 2), and
varying sample size \(n\) (Check 3).

\subsubsection*{Check 1: Constant \texorpdfstring{\(R\)}{R}}

For constant \(R\), we compare the averages of the finite-sample \(W,C,V\) with
\eqref{eq:4.14}--\eqref{eq:4.15} of Corollary~\ref{cor:4.3}.
Take the new input to be \(x\sim\mathcal N(0,cI_2)\) with \(c>0\).
Then \(K^*=cK\) and \(\bar R=c-1\).
The design compares each of \(E_{D_n,D_m^*}[W],E_{D_n,D_m^*}[C],E_{D_n,D_m^*}[V]\) with its formula.
When the denominator has a positive limit, it also compares \(A_n\) constructed from these averages
with \eqref{eq:4.16}.
Fixing the old distribution keeps \(\lambda,\nu,\kappa\) common across conditions, whereas \(\nu^*\)
must be evaluated for each new distribution (under the three conditions of Property 2,
\(\nu^*(cI_2)=c\,\nu\)).

\subsubsection*{Check 2: Nonconstant \texorpdfstring{\(R\)}{R}}

For nonconstant \(R\), we compare the coefficient in \(V\) proportional to \(\rho^2\) with the
\(\rho^2\) coefficient in \eqref{eq:4.12}.
The new input covariance is a positive definite, anisotropic \(\Sigma^*\) (Section 5.1).
The target for checking anisotropy in the isotropic design is the \(\rho^2\) coefficient
\(\lambda p_2+2\nu^{\psi^2}(1)+\kappa^{\psi^2}+d_\psi\) in \eqref{eq:4.12}.
As Property 3 shows, a term due to anisotropy remains in this coefficient.
Hence for nonconstant \(R\) we compute \(A_n\) from the general variance formula, not from
Corollary~\ref{cor:4.3}.
By Property 1, the averaged \(C\) equals its value when \(\Sigma^*\) is replaced by \(\bar cI_2\),
which is a case of constant \(R\).

\subsubsection*{Check 3: Varying the sample size \texorpdfstring{\(n\)}{n}}

When varying the sample size \(n\), we examine how the difference between the finite-sample
quantities and the asymptotic formulas changes with \(n\).
We hold the dimension, prior, old and new distributions, and limiting sample-size ratio \(\rho\)
fixed.
We vary \(n\) and compare the following quantities with their asymptotic formulas:
\(E_{D_n,D_m^*}[W],E_{D_n,D_m^*}[C],E_{D_n,D_m^*}[V],A_n\).
The comparison will show how the differences vary with sample size alongside quadrature error and
sampling variability at each point.
Section 4 gives no general convergence rate, so we do not assume a particular \(n^{-1/2}\) law.

\subsubsection*{Common treatment of the comparisons}

In all three comparisons, we separate the sources of error and evaluate the coefficients of the
theoretical formulas independently.
First, we will report quadrature error separately from sampling variability.
With the data fixed, we vary the grid spacing and integration range to check the stability of
\(W,C,V\) and the auxiliary quantities used in the comparisons.
We check the accuracy of \(C,V\) directly, since the accuracy of other moments cannot establish it.
We quantify sampling uncertainty across replicates and retain within-replicate correlations when
estimating \(A_n\) or differences from the theoretical formulas.

Second, we do not fit the coefficients of the asymptotic formulas (\(\lambda,\nu,\kappa\), and the
others) to the averages of \(W,C,V\) with which they are compared.
We evaluate them separately, from the corresponding fixed-temperature posterior moments, their
products, and covariance kernel integrals.
Agreement between two rearrangements of a single finite-sample identity serves as a computational
check.
We also distinguish a numerical check of integration by parts within the renormalized posterior from
a test of the finite-sample asymptotic approximation.

\subsection{Status of the numerical comparisons}

Numerical results will be reported in a later version.
We will specify the sample sizes, their ratio, the new input covariance, and the number of
replicates in the version reporting numerical results.

For the outstanding comparisons of correction terms, we will fix the coefficient estimation
procedure before making them.
The outstanding comparisons are the following.

\begin{itemize}
\item For nonconstant \(R\), comparison of the coefficient in \(V\) proportional to \(\rho^2\) with
the theoretical correction terms
\item For constant \(R\), comparison of \(A_n\) with \eqref{eq:4.16}
\item Comparison across values of \(n\) at fixed dimension
\item Comparison with anisotropic old inputs
\end{itemize}

Numerical agreement would not replace analytical checks of the noncompact Gaussian prior tails, the
required moments, all leading contributions and remainders, or passage to expectations over the data
for products of moments and kernel integrals.
The extension of Claim~\ref{claim:4.2} to this model remains separate from the numerical results
(Open Problem~\ref{op:5}).

%% file: sec6.tex
\setcounter{section}{5}
\section{Discussion}

This section discusses the scope of our results and what is needed to go beyond it.
Section 6.1 describes, for drift and higher-order changes, what is known and what is missing.
Section 6.2 describes the difficulties in extending numerical comparisons to larger models and local
posteriors.
Section 6.3 discusses the connection to experience replay and its limits.
Section 6.4 summarizes the scope of the results and the remaining Open Problems 1--5.

\subsection{Drift and higher-order changes}

Section 4 treats shape and higher-order changes that arise under (C1)--(C3) (Section 3.2).
For drift and for higher-order changes that violate (C3), we give no asymptotic formula (Remark
(Outside (C3)) in Section 3.2).
Below we describe, for each case, what we know and what we do not.

\textbf{Drift.} An asymptotic formula for drift requires quantities different from those for shape.
The issues are as follows.

\begin{itemize}
\item \textbf{Fractional moments.} In the local classification of Section 3, for a leading
contribution of drift type with \(\gamma_j<1\), the scale of the loss difference contains
\(n^{1-\gamma_j}t^{\gamma_j}\).
This is the expression in Section 3.2 that rewrites \(m\,\delta^*\circ g\) in terms of \(t_n\),
where \(t\) is the variable within the renormalized posterior that corresponds to \(t_n\).
The shape formulas thus do not apply directly.
We must handle fractional moments involving \(t^{\gamma_j}\widetilde R_j\), their expectations over
the data, and remainders.
\item \textbf{Choice of the new distribution.} The coefficients may scale differently for a fixed
new distribution and for a sequence in which the new distribution approaches the old one as the
sample size grows (in statistical terms, a sequence of local alternatives).
We leave a separate analysis of these regimes to future work.
\item \textbf{(C3) under covariate shift.} We do not address in this version whether (C3) follows,
under (C2), from covariate shift with \(q^*(x)\ll q(x)\) when the density ratio is unbounded.
\item \textbf{Representation of the coefficients.} We are not aware of a representation of the drift
formulas in terms of \(\lambda,\nu,\kappa\) alone, and we have not proved that none exists.
\end{itemize}

\textbf{Higher-order changes.} In every case, even when the leading contribution of the expected
loss difference vanishes, the fluctuation term \(\nu^*\) under the new distribution generally
persists.
Beyond this, the treatment of higher-order changes depends on whether (C3) holds.

\begin{itemize}
\item \textbf{When (C3) holds.} Under (C1) and (C2), Proposition~\ref{prop:3.2}(ii) gives an
analytic \(R\).
If \(R\) vanishes on the leading divisor components of all leading contributions, as in Example 4 of
Section 3.3, then under the assumptions of Claim~\ref{claim:4.2} we obtain the \(\bar R=0\) case of
Corollary~\ref{cor:4.3} (Section 4.4).
\item \textbf{When (C3) fails.} Even if the loss difference has higher order in the leading
coordinate \(u_1\), \(K^*\) may fail to be dominated by \(K\) in another direction, violating (C3).
Local order alone then does not guarantee that the contribution vanishes after integration.
We do not establish whether the formula for \(\bar R=0\) applies in this case.
\end{itemize}

\subsection{Larger models and local posteriors}

Extending numerical comparisons to larger models involves two difficulties.
Direct quadrature of posterior integrals is no longer feasible, and a local posterior alone does not
approximate the global posterior of Section 4.

The small-scale RRR of Section 5 provides a setting for computing finite-sample quantities by
deterministic quadrature and comparing them with the conditional asymptotic formulas.
Making the old inputs or the prior on \(\boldsymbol a\) anisotropic can change the finite-sample
averages of \(C\).
Whether such a change persists in the limiting coefficients \(\kappa^R,b_R\) is not established, so
this design does not by itself provide a check of these coefficients for nonconstant \(R\).

Direct posterior quadrature becomes difficult in larger RRR models or multilayer neural networks,
where approximate sampling needs consideration.
A possible first step is to compare quadrature and approximate sampling for the same quantities in a
small model to distinguish their estimation errors.
For neural networks, applicability of the analytic framework in Section 2 requires separate study,
for instance because ReLU is nonanalytic.

Posteriors that concentrate weight near trained parameters (local posteriors) are another direction
for future work.
Localization alone does not approximate the global posterior in Section 4.
We would need to evaluate the data-dependent center and strength of localization, the contribution
from outside the region, and the tails.
Our reference inverse temperature \(\beta=1\) also differs from \(\beta=1/\log n\) used to estimate
the local learning coefficient (LLC) \cite{lau2025llc,watanabe2013wbic}.

\subsection{Connection to experience replay}

The loss covariance of this paper can be related to experience replay only in an idealized setting.
Suppose that a Bayesian posterior with a fixed prior is formed from the retained old sample alone.
Then \(-C\) and \(-V\) are the first-order responses of the posterior means of the old and new
losses to placing weight on the new sample (Section 2.1).

Actual warm-start experience replay starts from parameters trained on all the old data and does not
correspond to this posterior \cite{rolnick2019}.
Moreover, \(C\) and \(V\) are first-order quantities at the starting point.
They do not predict the change when the new sample is added with full weight, and they do not
guarantee replay performance.

\subsection{Limitations and outstanding checks}

The results of Section 4 hold in a limited range of cases.
Cases outside this range and the verification of the assumptions from the learning model remain as
Open Problems 1--5.

\textbf{Scope of the results.} The results of Section 4 apply to the following cases.

\begin{itemize}
\item Fixed dimension.
\item Pole multiplicity \(m_{\mathrm{mult}}=1\).
Even at multiplicity one, we allow multiple leading contributions and dependence among them.
\item The factorization under the new distribution (the hypothesis of Proposition~\ref{prop:3.1})
holds.
It is either obtained from Proposition~\ref{prop:3.2}(i) or assumed directly under the new
distribution.
\item Every leading contribution has a shape representation.
In the shape regime, under (C1)--(C3) the original resolution for the old distribution gives a
common representation (Proposition~\ref{prop:3.2}).
\end{itemize}

\textbf{Remaining problems.}

\begin{itemize}
\item \textbf{Outside (C3) (Open Problem~\ref{op:1}).} Without (C3), the construction of a
resolution on which \(d^*(u)\) is a monomial times a unit and independence of the local-order
classification from the choice of resolution remain open (Remark (Outside (C3)) in Section 3.2, and
Section 6.1).
\item \textbf{Without (C1) and (C2) (Open Problem~\ref{op:2}).} The factorization under the new
distribution and analyticity of the mean of the coefficient also require separate verification.
\item \textbf{From finite samples to the limit (Open Problems~\ref{op:3} and~\ref{op:4}).} Passage
from finite samples to the renormalized posterior, control of nonleading contributions and
remainders, and passage to expectations over the data for products of moments and kernel integrals
remain open under the stated conditions (Assumptions A3--A5 of Section 4).
Identification with temperature derivative notation uses a separate additional condition
B\(_\beta\), which is not among the hypotheses of Claim~\ref{claim:4.2} (Section 4.6).
\item \textbf{Verification for RRR (Open Problem~\ref{op:5}).} Analytical verification of the
conditions for RRR, particularly integral estimates under a noncompact prior, is needed
independently of calculations of the local form and numerical comparisons.
\end{itemize}

Section 1.1 describes the relation to previous results.

\textbf{On applications.} Loss covariance, variance, and correlation describe the association
between old and new losses under the posterior before new data are added.
Their values alone cannot guarantee control of forgetting over the whole course of further training,
effective data selection, or improved robot success rates.
After verifying the mathematical conditions and performing the comparisons of Section 5, we must
assess practical effectiveness separately.

\paragraph{Open problems.}
\begin{openproblem}\label{op:1}
Without (C3), establish the existence of a resolution on which \(d^*(u)\) is a monomial times a
unit, and determine whether the classification by local order is independent of the choice of
resolution.
\end{openproblem}

\begin{openproblem}\label{op:2}
Without (C1) and (C2), establish the factorization under the new distribution, analyticity of the
mean of the coefficient, and existence of the required moments.
\end{openproblem}

\begin{openproblem}\label{op:3}
Justify passage from the finite-sample posterior to the renormalized posterior, including control of
nonleading contributions and remainders and replacement of coefficients by their limits (parts of A3
and A5).
\end{openproblem}

\begin{openproblem}\label{op:4}
Justify the boundary and integrability conditions for integration by parts at fixed temperature and
passage to expectations over the data for products of moments and kernel integrals (A3--A5).
The temperature condition B\(_\beta\) is optional.
\end{openproblem}

\begin{openproblem}\label{op:5}
Extend Claim~\ref{claim:4.2} to the RRR model of Section 5, whose Gaussian prior is not compactly
supported: replace the compactness in A0 by control of the prior tails, and establish condition (M)
and the limit \(\nu_n^*\to\nu^*\).
\end{openproblem}

\section{Conclusion}

The aim of this paper was to derive, for singular models, asymptotic formulas, after averaging over
the data, for the covariance between the old and new losses and for the variance of the new loss
under the posterior given the old sample.
Under (C1) and (C2), for the case \(|K^*|\le c_0K\) near the zeros of \(K\) (condition (C3)), we
proved a common representation of the two expected losses (Proposition~\ref{prop:3.2}) and
covariance and variance identities within the renormalized posterior (Proposition~\ref{prop:4.1}).
Under Assumptions A0--A5, these identities yield asymptotic formulas for both quantities
(Claim~\ref{claim:4.2}).
The part of the averaged variance that is quadratic in the sample-size ratio is not determined by
the average ratio of the two expected losses alone; whether the same holds for the covariance is not
settled by our examples.

Three problems remain for future work.
The first is to derive Assumptions A3--A5 from conditions on the learning model.
The second is to obtain asymptotic formulas when the domination (C3) of the expected loss fails, and
to show that the classification by local order does not depend on the choice of resolution of
singularities (Sections 6.1 and 6.4).
The third is to carry out the numerical comparisons and to extend them to larger models (Sections 5
and 6.2).
Once these are settled, the common representation could be used to study measures of forgetting
based on \(C\), forward and backward transfer, and repeated additions of data; this paper treats a
single addition.
Whether \(A_n\) can guide the choice of additional data is also a question for that stage.

\section*{Use of AI Tools}

We used large language model assistants (Claude, Anthropic; Codex, OpenAI) to edit the wording of
the manuscript, to translate it from Japanese into English, to search the literature, and to assist
in drafting and checking derivations and calculations.
The research questions, the choice and formulation of the results, and the content of the manuscript
were determined by the authors.
The authors verified the statements, proofs, and calculations, and take full responsibility for the
content of this paper.

%% file: appendix.tex
\appendix

\section{Proofs of Proposition~\ref{prop:2.1} and Proposition~\ref{prop:2.2}}

This appendix proves the two propositions of Section 2.2.
Proposition~\ref{prop:2.1} states that \(A_n\) equals the correlation coefficient of the
posterior-centered old and new losses.
Proposition~\ref{prop:2.2} gives \eqref{eq:2.1} and \eqref{eq:2.2} for \(C\) and \(V\) after
expectation over the new sample.

\emph{Proof of Proposition~\ref{prop:2.1}.} Conditional on both samples, \(\widetilde X\) and
\(\widetilde Y\) have posterior mean zero.
The posterior covariance of \(\widetilde X\) and \(\widetilde Y\) is \(C\), and their posterior
variances are \(W\) and \(V\), respectively.
By the laws of total covariance and total variance,
\[
 \operatorname{Cov}(\widetilde X,\widetilde Y)=E_{D_n,D_m^*}[C],\qquad
 \operatorname{Var}(\widetilde X)=E_{D_n,D_m^*}[W],\qquad
 \operatorname{Var}(\widetilde Y)=E_{D_n,D_m^*}[V].
\]
Substitution into the definition of correlation gives
\(A_n=\operatorname{Corr}(\widetilde X,\widetilde Y)\).
The bound \(|A_n|\le1\) follows from the Cauchy--Schwarz inequality.
\(\square\)

\emph{Proof of Proposition~\ref{prop:2.2}.} By the assumed square integrability, Fubini's theorem
allows us to interchange expectation \(E_{D_m^*}[\,\cdot\,]\) over the new sample and expectation
\(E_w[\,\cdot\,]\) under the posterior.
Define the posterior-centered function by
\[
 \widetilde f(z,w):=f(z,w)-E_w[f(z,w)],\qquad
 \widetilde K^*(w):=K^*(w)-E_w[K^*(w)].
\]
Then
\[
 E_{Z\sim q^*}[\widetilde f(Z,w)]=\widetilde K^*(w).
\]
By \(mK_m^*(w)=\sum_{r=1}^m f(Z_r^*,w)\) and linearity of covariance,
\[
 E_{D_m^*}[C\mid D_n]
 =\sum_{r=1}^m
 E_{D_m^*}\bigl[E_w[(nK_n(w)-E_w[nK_n(w)])\widetilde f(Z_r^*,w)]\bigr]
 =m\operatorname{Cov}_w(nK_n(w),K^*(w)).
\]
On the other hand,
\[
 V=\sum_{r,s=1}^m
 E_w[\widetilde f(Z_r^*,w)\widetilde f(Z_s^*,w)].
\]
Each term with \(r=s\) has expectation \(E_{Z\sim q^*}[\operatorname{Var}_w[f(Z,w)]]\) over the new
sample.
For the terms with \(r\ne s\), independence of the new observations gives expectation
\(E_w[\widetilde K^*(w)^2]=\operatorname{Var}_w[K^*(w)]\) for each.
Hence
\[
 E_{D_m^*}[V\mid D_n]
 =mE_{Z\sim q^*}[\operatorname{Var}_w[f(Z,w)]]
 +m(m-1)\operatorname{Var}_w[K^*(w)].
\]
Rearranging gives \eqref{eq:2.2}. \(\square\)

\section{Calculations in the regular case}

This appendix gives two calculations for the regular case of Section 2.3.
Appendix B.1 derives \eqref{eq:2.3} from the Gaussian approximation.
Appendix B.2 computes the coefficients of Claim~\ref{claim:4.2} in the same setting.
Section 4.5 states that, with these coefficients, the leading terms of Claim~\ref{claim:4.2} agree
with \eqref{eq:2.3}.

In Appendix B, \(\vartheta\) denotes the rescaled parameter \(\sqrt n\,(w-w_0)\), and \(g\) denotes
not a resolution map but the sum of the scores of the new sample.
We write observations as capital \(Z\) and \(Z_r^*\).

\subsection{Leading terms under the Gaussian approximation}

We derive \eqref{eq:2.3} of Section 2.3.
Set \(\vartheta:=\sqrt n\,(w-w_0)\) and expand \(f(Z,w)\) to second order around \(w_0\).
We have \(\nabla K(w_0)=0\), and, under the usual regularity conditions, realizability under the old
distribution gives \(\operatorname{Cov}_{Z\sim q}(\nabla f(Z,w_0))=I\) for the covariance matrix.
Thus for large samples,
\[
 nK_n(w)\approx\tfrac12\vartheta^{\mathsf T}I\vartheta-\eta^{\mathsf T}I\vartheta,\qquad
 \eta:=-I^{-1}\frac1{\sqrt n}\sum_{i=1}^n\nabla f(Z_i,w_0),
\]
and the law of \(\eta\) is approximated by \(\mathcal N(0,I^{-1})\).
We approximate the posterior of \(\vartheta\) by the Gaussian law \(\mathcal N(\eta,I^{-1})\).
Setting \(\zeta:=\vartheta-\eta\) gives \(\zeta\sim \mathcal N(0,I^{-1})\) under the posterior, and
\[
 nK_n(w)\approx\tfrac12\zeta^{\mathsf T}I\zeta-\tfrac12\eta^{\mathsf T}I\eta.
\]
For the new sample, under the assumption \(\nabla K^*(w_0)=0\),
\[
 mK_m^*(w)\approx\tfrac\rho2\vartheta^{\mathsf T}I^*\vartheta-\sqrt\rho\,g^{\mathsf T}\vartheta,\qquad
 g:=-\frac1{\sqrt m}\sum_{r=1}^m\nabla f(Z_r^*,w_0),
\]
and the law of \(g\) is approximated by \(\mathcal N(0,J^*)\).
The variable \(g\) is independent of \(\eta\).

The odd moments of a centered Gaussian vanish, and for symmetric matrices \(A,B\) we have
\(\operatorname{Cov}(\zeta^{\mathsf T}A\zeta,\zeta^{\mathsf T}B\zeta)=2\operatorname{tr}(AI^{-1}BI^{-1})\).
Substituting \(\vartheta=\zeta+\eta\) and applying these identities with \(\eta\) and \(g\) fixed
gives
\[
 W\approx\frac d2,\qquad
 C\approx\frac\rho2\operatorname{tr}(I^{-1}I^*),
\]
\[
 V\approx\frac{\rho^2}{2}\operatorname{tr}\bigl((I^{-1}I^*)^2\bigr)
 +(\rho I^*\eta-\sqrt\rho\,g)^{\mathsf T}I^{-1}(\rho I^*\eta-\sqrt\rho\,g).
\]
The right-hand sides for \(W\) and \(C\) are independent of \(\eta\) and \(g\).
Averaging the right-hand side for \(V\) over \(g\) and \(\eta\) and using \(E[gg^{\mathsf T}]=J^*\)
and \(E[\eta\eta^{\mathsf T}]=I^{-1}\) gives
\[
 \frac{3\rho^2}{2}\operatorname{tr}\bigl((I^{-1}I^*)^2\bigr)+\rho\operatorname{tr}(I^{-1}J^*).
\]
This gives \eqref{eq:2.3}.
Substituting its right-hand sides into the definition of \(A_n\) gives \eqref{eq:2.4}.

The above calculation assumes \(\nabla K^*(w_0)=0\).
When \(\nabla K^*(w_0)\ne0\), the right-hand side of the approximation for \(mK_m^*(w)\) gains an
additional linear term proportional to \(\sqrt n\), and this approximation does not apply.

\subsection{Correspondence with the coefficients in Claim~\ref{claim:4.2}}

This subsection computes the coefficients in Claim~\ref{claim:4.2} for the regular case of Section
4.5.
The notation of this subsection is defined in the main text: \(X_{\mathrm{ren}}\),
\(Y_{\mathrm{ren}}\), \(\psi\), \(\kappa^H\), and \(\nu^*\) in Section 4.1; \(W_{\mathrm{ren}}\),
\(C_{\mathrm{ren}}\), and \(V_{\mathrm{ren}}\) in Proposition~\ref{prop:4.1}; and \(r_1\) and
\(b_R\) in Section 4.3, before \eqref{eq:4.10}.
The results are

\begin{itemize}
\item \(\kappa=0\), \(2\nu^*=\operatorname{tr}(I^{-1}J^*)\)
\item \(r_1=\bar r\), \(b_R=0\), \(\kappa^R=0\)
\end{itemize}

Here \(\bar r\) is the uniform average of \(R_j\) over directions and equals
\(\bar r=\operatorname{tr}(I^{-1}I^*)/d-1\) of Section 4.5.
We obtain \(\kappa\) and \(\nu^*\) by matching the renormalized posterior with the Gaussian
approximation of Appendix B.1.
We obtain \(r_1\) and \(b_R\) from the uniform distribution of the direction of \(\vartheta\).
We obtain \(\kappa^R\) by using these in \eqref{eq:4.6}.

\textbf{\(\kappa\) and \(\nu^*\).} First, we match the renormalized posterior with the Gaussian
approximation.
The variables of the renormalized posterior in Section 4.1 correspond via
\(t=\tfrac12\vartheta^{\mathsf T}I\vartheta\) and \(\sqrt t\,\xi=\eta^{\mathsf T}I\vartheta\).
The renormalized posterior of \(\vartheta\) is the Gaussian law \(\mathcal N(\eta,I^{-1})\).
Write the new-sample process as \(\sqrt t\,\xi^*=g^{\mathsf T}\vartheta\).
Since \(t\psi=\tfrac12\vartheta^{\mathsf T}I^*\vartheta\),
\[
 X_{\mathrm{ren}}=\tfrac12\zeta^{\mathsf T}I\zeta-\tfrac12\eta^{\mathsf T}I\eta,\qquad
 Y_{\mathrm{ren}}=\tfrac\rho2\vartheta^{\mathsf T}I^*\vartheta-\sqrt\rho\,g^{\mathsf T}\vartheta,\qquad \vartheta=\zeta+\eta.
\]
These expressions have the same form as the right-hand sides of the approximations in Appendix B.1.
Thus the variances and covariance \(W_{\mathrm{ren}}\), \(C_{\mathrm{ren}}\), and
\(V_{\mathrm{ren}}\) under the renormalized posterior equal the right-hand sides for \(W\), \(C\),
and \(V\) in Appendix B.1, respectively, and
\[
 E_\xi\bigl[E_{\xi^*}[V_{\mathrm{ren}}]\bigr]
 =\frac{3\rho^2}{2}\operatorname{tr}\bigl((I^{-1}I^*)^2\bigr)+\rho\operatorname{tr}(I^{-1}J^*).
\]
Comparison with \eqref{eq:4.1} gives \(\kappa=0\).
Comparing with the term proportional to \(\rho\) in \eqref{eq:4.7} gives
\(2\nu^*=\operatorname{tr}(I^{-1}J^*)\).

\textbf{\(r_1\).} The identity \(r_1=\bar r\) follows from the uniform distribution of the direction
of \(\vartheta\).
Averaging also over \(\eta\) gives \(\vartheta\sim \mathcal N(0,2I^{-1})\).
The direction of \(\vartheta\) is uniform with respect to the inner product induced by \(I\) and
independent of the magnitude \(t\).
The function \(R_j\) depends only on direction, and its uniform mean is \(\bar r\).
Even if we fix the magnitude \(\eta^{\mathsf T}I\eta\) of \(\eta\) and average only over its
direction, the direction of \(\vartheta\) is uniform, so \(\langle R\rangle\) averages to
\(\bar r\).
Hence \(r_1=\bar r\).

\textbf{\(b_R\).} The identity \(b_R=0\) follows from the independence of \(t\) and direction.
Since \(\langle t\rangle=(d+\eta^{\mathsf T}I\eta)/2\) depends only on the magnitude of \(\eta\), we
have \(E_\xi[\langle t\rangle\langle R\rangle]=d\,\bar r\).
Independence of \(t\) and direction gives \(E_\xi[\langle tR\rangle]=d\,\bar r\).
Thus \(b_R=0\).

\textbf{\(\kappa^R\).} The identity \(\kappa^R=0\) follows by averaging both sides of \eqref{eq:4.6}
over \(\eta\) and comparing them.
Averaging the right-hand side of \eqref{eq:4.6} over \(\eta\) gives
\(\rho\{\lambda(1+r_1)-\kappa-\kappa^R-\lambda b_R\}\).
The left-hand side equals \(\tfrac\rho2\operatorname{tr}(I^{-1}I^*)=\rho\lambda(1+\bar r)\), so
\(\kappa^R=0\).

\section{Proof of Proposition~\ref{prop:3.2}}

Fix a chart and suppose that the standard form \eqref{eq:2.5} under the old distribution holds.
By the assumptions of Section 2.3 and analyticity of \(g\), \(u\mapsto f(\cdot,g(u))\) is an
analytic function with values in \(L^s(q)\), and we can expand

\[
 f(\cdot,g(u))=\sum_\alpha c_\alpha u^\alpha.
\]

Under (C2), the same function is also analytic with values in \(L^{s^*}(q^*)\) and has an expansion
\(\sum_\alpha c^*_\alpha u^\alpha\).
The proof proceeds through two lemmas and then (i), (ii), and (iii) in order.

\begin{lemma}[Equality of the expansion coefficients]
\label{lem:C.1}%
Under (C1) and (C2), for each \(\alpha\) we have \(c_\alpha=c^*_\alpha\) \(q^*\)-almost everywhere.
\end{lemma}

\begin{proof}
Choose a polydisc in both domains of convergence.
For each \(\alpha\), consider the forward difference quotient with step \(h_n=2^{-n}\),

\[
 \frac{1}{\alpha!\,h_n^{|\alpha|}}
 \sum_{0\le j\le\alpha}(-1)^{|\alpha-j|}\binom{\alpha}{j}
 f(z,g(h_n j)).
\]

This is the same function of \(z\) for both measures.
On monomials the difference annihilates terms whose exponent is smaller than \(\alpha\) in some
component and extracts the coefficient of the term with exponent \(\alpha\).
All remaining terms have total degree at least \(|\alpha|+1\).
Absolute convergence in norm therefore bounds the norm of the difference between the quotient and
the coefficient by \(O(h_n)\) in both expansions.
The error norms are summable, so the absolute errors are summable almost everywhere under each
measure.
The entire sequence of difference quotients converges \(q\)-almost everywhere to \(c_\alpha\) and
\(q^*\)-almost everywhere to \(c^*_\alpha\).
By (C1), a set of probability \(0\) under the old distribution can also be discarded under the new
distribution.
Hence, as limits of the same sequence, \(c_\alpha=c^*_\alpha\) \(q^*\)-almost everywhere.
\end{proof}

\begin{lemma}[Division by a monomial]
\label{lem:C.2}%
Let \(h\) be a real analytic function on the chart such that, for a multi-index \(\beta\) and a
constant \(c_0\), we have \(|h(u)|\le c_0|u^\beta|\).
Then there is an analytic function \(\tilde h\) such that \(h=u^\beta\tilde h\) and
\(|\tilde h|\le c_0\).
\end{lemma}

\begin{proof}
Suppose \(\beta_1\ge1\).
On \(u_1=0\) we have \(h=0\).
The constant term in the power series in \(u_1\) vanishes identically since it vanishes on an open
set of the remaining variables.
Thus there is an analytic \(h_1\) such that \(h=u_1h_1\).
Division on \(u_1\ne0\) and continuity extend the bound \(|h_1(u)|\le c_0|u^{\beta-e_1}|\) to
\(u_1=0\).
For an orthant chart, taking the remaining coordinates in the open orthant on the face \(u_1=0\)
again gives an open set in those coordinates.
It suffices to repeat this division in the relevant coordinates a total of \(|\beta|\) times.
\end{proof}

\emph{Proof of (i).} By uniqueness of the coefficients, analytic divisibility of \(f(\cdot,g(u))\)
by \(u^k\) is equivalent to the following condition: whenever the componentwise inequality
\(\alpha\ge k\) fails for a multi-index \(\alpha\), we have \(c_\alpha=0\).
The quotient is then \(\sum_{\alpha\ge k}c_\alpha u^{\alpha-k}\).
By the standard form \eqref{eq:2.5}, this condition holds under the old distribution.
By Lemma~\ref{lem:C.1}, coefficients that vanish under the old distribution also vanish under the
new one.
We can thus set \(a^*(\cdot,u)=\sum_{\alpha\ge k}c^*_\alpha u^{\alpha-k}\).
For positive polyradii, shifting the exponents by \(k\) merely multiplies the absolute convergence
bound by the corresponding inverse powers of the radii.
The series therefore converges absolutely in norm on the same polydisc.
Equality of coefficients gives, for each \(u\), the identity \(a^*=a\) \(q^*\)-almost everywhere.
Since \(q^*\) is a probability measure and \(s^*\ge1\), expectation is a bounded linear functional
on \(L^{s^*}(q^*)\).
Taking expectations term by term proves analyticity of \(\mu^*\), and Proposition~\ref{prop:3.1}
gives \(K^*\circ g=u^k\mu^*\) and \(\delta^*\circ g=u^kd^*(u)\).

\emph{Proof of (ii).} By (i), \(K^*\circ g\) is analytic, and (C3) bounds its absolute value by
\(c_0u^{2k}\).
Applying Lemma~\ref{lem:C.2} with \(h=K^*\circ g\) and \(\beta=2k\) and writing the quotient as
\(1+R\) gives the representation and bound in (ii).
The identities \(d^*(u)=u^kR\) and \(\delta^*\circ g=u^{2k}R\) follow by subtracting
\(K\circ g=u^{2k}\).
The values on \(\{u_1=0\}\) are determined by continuity of the analytic function \(R\).
When \(K^*\ge0\), the quotient \(1+R\) is also nonnegative.

\emph{Proof of (iii).} The representation in (iii) gives \(|K^*\circ g|\le(\sup|1+R|)\,K\circ g\) on
each chart.
Taking the maximum of the finitely many bounds gives (C3) in a neighborhood of \(W_0\).
\(\square\)

\section{Terminology for resolution of singularities}

We collect the terms for resolution of singularities used in this paper.
For details, see \cite{watanabe2009}.

\begin{itemize}
\item \textbf{Resolution of singularities}\enspace The zero set of an analytic function \(K\) is in
general not smooth (e.g., the zero set of \(K=\tfrac12a^2b^2\) is the union of two lines, which
intersect at the origin).
With a suitable choice of an analytic map \(g\) from another manifold \(\mathcal M\), \(K(g(u))\)
takes the form of a monomial \(u^{2k}\) in each local coordinate \(u\) of \(\mathcal M\).
We call such a \(g\) a resolution map.
Its existence follows from Hironaka's theorem.
\item \textbf{Chart, local coordinates}\enspace Coordinates \(u=(u_1,\ldots,u_d)\) defined on a part
of \(\mathcal M\) are called local coordinates, and their domain is called a chart.
The manifold \(\mathcal M\) is covered by finitely or countably many charts, and \eqref{eq:2.5}
holds on each chart.
The exponent \(k\) differs between charts.
\item \textbf{Blow-up}\enspace The basic operation for constructing a resolution map.
For example, for \(\boldsymbol a=(a_1,a_2)\), set \(\boldsymbol a=(u_1,u_1v)\).
Then \(u_1\) represents the magnitude of \(\boldsymbol a\) together with a sign
(\(\lVert\boldsymbol a\rVert=|u_1|\sqrt{1+v^2}\)), and \(v\) its direction.
The single point \(\boldsymbol a=0\) is replaced by a set with the direction \(v\) as its
coordinate, namely \(\{u_1=0\}\) (Section 3.3).
\item \textbf{Divisor component}\enspace Within a chart, \(K\circ g=u^{2k}\) equals \(0\) on the
hyperplanes \(\{u_i=0\}\) of the coordinates with \(k_i>0\).
We call each of these hyperplanes a divisor component, following the terminology of algebraic
geometry.
Several divisor components may intersect within one chart.
\item \textbf{Leading divisor component, leading contribution}\enspace A divisor component attaining
the learning coefficient \(\lambda\) is called a leading divisor component, and a pair of a chart
and a leading divisor component is called a leading contribution (Section 3.2).
For large sample sizes, the leading term of an integral with respect to the posterior arises from a
neighborhood of the leading divisor components.
\item \textbf{Learning coefficient, multiplicity}\enspace The exponents \(\lambda\) and
\(m_{\mathrm{mult}}\) for which the normalizing integral based on the likelihood ratio relative to
\(w_0\), \(\int_{\mathcal W}\exp\{-\beta nK_n(w)\}\varphi(w)\,dw\) (that is, the normalizing
constant after removing the factor \(\exp\{-\beta nL_n(w_0)\}\)), scales as
\(n^{-\lambda}(\log n)^{m_{\mathrm{mult}}-1}\) as \(n\to\infty\), up to a leading random factor that
depends on the sample.
The quantity \(\lambda\) is also called the real log canonical threshold.
In the regular case, \(\lambda=d/2\) and \(m_{\mathrm{mult}}=1\).
\item \textbf{Unit}\enspace An analytic function that is nowhere equal to \(0\) on the region under
consideration.
A monomial times a unit has the same zeros as the monomial.
\item \textbf{Orthant}\enspace A region in which the sign of each coordinate is fixed (e.g.,
\(u_1\ge0,\ldots,u_d\ge0\)).
When the parameter set is defined by inequalities, the domain of a chart can take this form.
\end{itemize}

\section{Proof of Proposition~\ref{prop:4.1}}

Applying the integration by parts in \(t\) that gives \eqref{eq:4.8} to integrals containing
\(\sqrt t\,\xi H\) and \(tH\) and using \(t\partial_t(\sqrt t\,\xi)=\sqrt t\,\xi/2\) gives

\[
 \langle t\sqrt t\,\xi H\rangle=(\lambda+\tfrac12)\langle \sqrt t\,\xi H\rangle
 +\tfrac12\langle t\xi^2H\rangle,\qquad
 \langle t^2H\rangle=(\lambda+1)\langle tH\rangle
 +\tfrac12\langle t\sqrt t\,\xi H\rangle.
 \tag{4.9}
 \label{eq:4.9}
\]

\noindent Hence

\[
 \langle t^2H\rangle=(\lambda^2+\lambda)\langle H\rangle
 +(\lambda+\tfrac34)\langle \sqrt t\,\xi H\rangle
 +\tfrac14\langle t\xi^2H\rangle.
\]

Substituting directly into the variance of \(X_{\mathrm{ren}}=t-\sqrt t\,\xi\) and into
\(\operatorname{Cov}(X_{\mathrm{ren}},tH)\) and subtracting the products of means gives

\[
 \operatorname{Var}(X_{\mathrm{ren}})=\lambda+\kappa_1,\qquad
 \operatorname{Cov}(X_{\mathrm{ren}},tH)=\lambda\langle H\rangle
 -\lambda\operatorname{Cov}(t,H)-\kappa_H.
\]

Use \(H=\psi=1+R\) (Section 4.1) in the latter expression and expand \(Y_{\mathrm{ren}}\) to obtain
\eqref{eq:4.2}; here we use that \(\kappa_H\) is linear in \(H\), so that
\(\kappa_\psi=\kappa_1+\kappa_R\).
Using \(H=\psi^2\) in the second-moment formula and subtracting \(\langle t\psi\rangle^2\) gives
\eqref{eq:4.4}--\eqref{eq:4.5}.
Equation \eqref{eq:4.3} expands the variance of \(Y_{\mathrm{ren}}\).
Finally, centering and independence of the new-sample process make the cross-covariances vanish on
averaging over that process.
Since \(E_{\xi^*}[\operatorname{Var}(\sqrt t\,\xi_j^*(u))]=Q_{\Pi_\xi}(G^*)\), we obtain
\eqref{eq:4.6}--\eqref{eq:4.7}.
\(\square\)